%% file: main_arxiv.tex
\documentclass[pagebackref,breaklinks,colorlinks,allcolors=hkugreen]{hku}

\usepackage{url}
\usepackage{makecell}

\usepackage{epsfig}
\usepackage{graphicx}
\usepackage{wrapfig}
\usepackage{amsmath}
\usepackage{amssymb}
\usepackage{fontawesome5}
\usepackage{graphicx}
\usepackage{amsmath}
\usepackage{amssymb}
\usepackage{booktabs}
\usepackage[ruled,vlined]{algorithm2e}
\usepackage{algorithmic}
\usepackage{colortbl} 
\usepackage{booktabs} 
\usepackage{multirow, booktabs, graphicx, xcolor, colortbl, tikz}
\usetikzlibrary{tikzmark}
\usepackage{makecell}
\usepackage{siunitx} 
\usepackage{mdframed}
\usepackage{tablefootnote} 

\newcolumntype{g}{>{\columncolor{gray!30}}c}

\definecolor{citecolor}{HTML}{00543D}
\hypersetup{
    colorlinks=true,%
    citecolor=citecolor,%
    filecolor=citecolor,%
    linkcolor=citecolor,%
    urlcolor=citecolor
}

\tcbuselibrary{skins}

\definecolor{userbg}{RGB}{245, 245, 245}
\definecolor{userborder}{RGB}{199, 224, 211}
\definecolor{userfont}{RGB}{0, 0, 0}

\tcbset{
  enhanced,
  boxrule=1pt,
  colback=userbg,
  colframe=userborder,
  fonttitle=\bfseries,
  coltitle=userfont,
  boxsep=5pt,
  arc=5pt,
  outer arc=5pt,
  left=10pt,
  right=10pt,
  top=2pt,
  bottom=2pt,
  attach boxed title to top left={yshift=-0.25\baselineskip-1mm,xshift=2mm},
  boxed title style={
    colback=userborder,
    sharp corners,
    rounded corners=northeast,
    arc=3pt,
    outer arc=3pt,
    boxrule=0pt,
    boxsep=2pt,
  },
}
\usepackage{pgf}
\usepackage{adjustbox}

\usepackage{multirow}
\usepackage{colortbl} 
\usepackage{booktabs}
\usepackage{tcolorbox} 
\usepackage{enumitem}
\usepackage{graphicx}
\usepackage{multirow}
\usepackage{array}
\definecolor{listcolor}{RGB}{0,84,61}
\usepackage{url}
\usepackage{caption}
\usepackage{titletoc}

\newcommand{\sem}{composer}
\newcommand{\spa}{patch}

\newcommand{\maketitlesupplementary}{%
  \newpage
  \noindent{\huge\sffamily\bfseries Appendix\par}
  \vspace{0.5cm}
}

\title{What and Where: Side-Decoupled Language-Image Pre-Training}

\author[1]{Jinghua Hou}
\author[1,\dagger]{Zhe Liu}
\author[1]{Yuxiang Lu}
\author[1]{Zhenya Yang}
\author[1,\text{\faEnvelope[regular]}]{Hengshuang Zhao}

\affiliation[1]{The University of Hong Kong}
\contribution[\dagger]{Project Lead}
\contribution[\text{\faEnvelope[regular]}]{Corresponding Author}
\abstract{
Multimodal large language models (MLLMs) predominantly rely on CLIP-style vision encoders trained with image--text contrastive learning, leading to a limitation when MLLMs are deployed in the physical world. Recent works attempt to enhance the spatial capability of CLIP-style vision encoders. However, by incorporating both semantic and spatial information into the same patch tokens, these methods ultimately end up sacrificing one capability in exchange for the other. Taking inspiration from biological vision, where semantic (``what'') and spatial (``where'') information are processed by separate cortical pathways, we model the two information as decoupled token sets within a single encoder. We present Side-Decoupled Language-Image Pre-Training (SdLIP), a vision foundation model that decouples visual representation into a full set of {\spa} tokens and a small set of learnable {\sem} tokens. The {\sem} tokens interact with the {\spa} tokens and are aligned to language through captioning supervision on image--text pairs, while the {\spa} tokens are preserved through spatial alignment with the pre-trained SSL backbone. SdLIP surpasses the spatial capability of DINOv3 backbone on depth estimation and semantic segmentation, matches SigLIP2 on general VQA, and achieves the best overall spatial intelligence while substantially improving robotic intelligence. These results suggest that decoupling the ``what'' and the ``where'' into complementary token sets inside one encoder is a practical method toward stronger visual representation for physical intelligence.
}

\project{\href{https://almoonysl.github.io/projects/sdlip}{\sffamily \fontsize{8.8pt}{11pt}\selectfont \texttt{https://almoonysl.github.io/projects/sdlip}}}

\begin{document}
\maketitle
\input{contents/0_intro}
\input{contents/1_related_works}
\input{contents/2_methods}
\input{contents/3_exps}
\input{contents/4_conclusion}
\clearpage
{
    \small
    \bibliographystyle{ieeenat_fullname}
    \bibliography{main}
}

\input{contents/6_supp}

\end{document}

%% file: contents/0_intro.tex
\begin{figure}[h]
\centering
\includegraphics[width=0.99\linewidth]{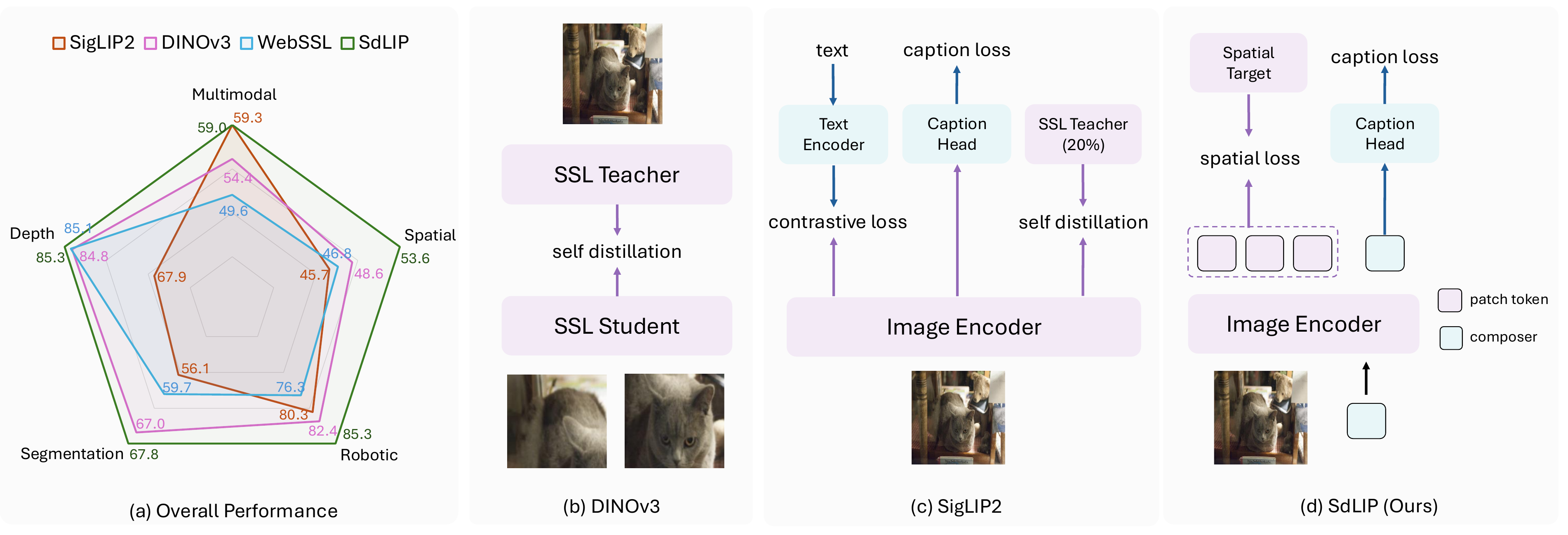}
\caption{
\textbf{Pre-training paradigms and overall performance.} (a) SdLIP achieves leading performance on multimodal understanding, spatial intelligence, robotic intelligence, segmentation, and depth estimation, while SigLIP2 and DINOv3 each dominate only their respective domains. (b) DINOv3 aligns an SSL student with an SSL teacher via self-distillation, yielding strong spatial features without language alignment. (c) SigLIP2 aligns an image encoder with a text encoder and a caption head, and introduces a SSL teacher in the final training stage, yielding strong global semantics but weak spatial representation. (d) Our side-decoupled pre-training introduces a small set of {\sem} tokens alongside the {\spa} tokens, and applies the caption loss and the spatial loss to separate token sets within a single encoder.
}
\label{fig_intro}
\end{figure}

\section{Introduction}
\label{sec:intro}

Vision encoders are the perceptual foundation of multimodal large language models (MLLMs)~\cite{liu2023visual,bai2023qwenvl,zhu2025internvl3,bai2025qwen3vl}, and two pre-training paradigms become mainstream choices. Contrastive language--image pre-training~\cite{xu2024demystifying,zhai2023sigmoid,tschannen2025siglip,sun2023eva,sun2024eva,chuang2026meta} yields representations with strong global semantics and native alignment to text, and has therefore become the default choice for MLLMs. Image-only self-supervised learning (SSL)~\cite{caron2021emerging,he2022masked,caron2021emerging,oquab2023dinov2,simeoni2025dinov3,chen2020improved,chen2021empirical,he2020momentum} yields representations with strong spatial and fine-grained understanding, and has long been the backbone of vision-centric tasks such as depth estimation and segmentation, yet it is largely ignored in multimodal modeling because its representations is not as well-aligned with language.

Real world is three-dimensional, physical, and geometric, and a growing line of work builds physical intelligence directly on top of MLLMs: vision--language--action (VLA) models such as RT-2~\cite{brohan2023rt}, OpenVLA~\cite{kim2024openvla}, and $\pi_0$~\cite{black2024pi_0} inherit not only the MLLM architecture and training recipe but also its CLIP-style vision encoder. However, emerging spatial-intelligence benchmarks~\cite{yang2025thinking,cai2026scaling,yang2026cambrian} reveal that such models struggle precisely where spatial understanding is required. This naturally raises a question: \textit{are visual representations designed for multimodal chat really suitable for physical intelligence?} SSL encoders are exactly optimized for spatial capabilities, but their lack of language alignment has kept them out of the MLLM design space.

Several recent works attempt to close this gap, yet none reconciles the two paradigms within a single encoder. SigLIP2~\cite{tschannen2025siglip} grafts SSL-style dense objectives onto contrastive training only in the final 20\% of the schedule, but its dense features remain well behind pure SSL models. WebSSL~\cite{fan2025scaling} shows that visual SSL scaled on web data approaches CLIP-level multimodal performance, but still trails DINOv3~\cite{simeoni2025dinov3} on vision-centric tasks. PE~\cite{bolya2026perception} ultimately ships separate spatial and semantic models rather than a unified representation. Across these solutions, spatial and semantic supervision are forced to compete for the same tokens, so existing encoders trade SSL-level spatial capability against CLIP-level semantic capability instead of delivering both.


We argue that this tension arises because spatial and semantic understanding are treated as one capability forced into a single homogeneous stream. Biological vision avoids such interference by two pathways design: the ventral and dorsal cortical pathways separately encode \emph{what} an object is and \emph{where} it is situated in space~\cite{goodale1992separate}. Inspired by this principle, we present SdLIP, a vision foundation model built with decoupled visual representation on top of an SSL backbone (Figure~\ref{fig_intro}(d)). Concretely, we introduce a small set of learnable {\sem} tokens, initialized from the class token, to decouple caption supervision from the full set of {\spa} tokens. Through shared attention, these {\sem} tokens not only aggregate image semantics but also feed language-aligned context back into the {\spa} tokens, allowing semantic learning to reorganize and strengthen the spatial representation. We train the {\sem} tokens through a projector into a frozen small caption head on large-scale image--text pairs, while a separate shallow projector anchors the projected {\spa} tokens to the frozen SSL backbone, allowing these spatial features to be updated with the backbone. The SSL teacher thus provides a spatial foundation rather than an upper bound. After pre-training, the vision encoder remains frozen for all downstream tasks: dense prediction with linear probe, MLLM training following Cambrian-1~\cite{tong2024cambrian}, spatial intelligence fine-tuning, and VLA training for robotic intelligence.

Across this suite, SdLIP outperforms SSL backbone on spatial representation while acquiring competitive semantic representation (Figure~\ref{fig_intro}(a)). On vision-centric dense prediction it substantially outperforms DINOv3~\cite{simeoni2025dinov3} and SigLIP2~\cite{tschannen2025siglip}. On general VQA, an SdLIP-based MLLM achieves competitive performance compared to SigLIP2 and clearly surpasses DINOv3. The advantage is greatest where space matters most: SdLIP attains the best average across eight spatial-intelligence benchmarks among all compared open-source models. On robotic intelligence, SdLIP achieves best average success on LIBERO~\cite{liu2023libero}, compared to other vision encoders, and completes longer task chains on CALVIN~\cite{mees2022calvin}. These results indicate that a single encoder can simultaneously deliver SSL-level spatial representation and CLIP-level semantic representation once the two are decoupled at the token level rather than forced to compete on the same tokens.

Our contributions are summarized as follows:
\begin{itemize}
    \item Inspired by the separate what/where pathways of biological vision, we propose to decouple spatial and semantic supervision at the token level while preserving cross-token interaction. In SdLIP, a small set of learnable {\sem} tokens aggregate language-aligned semantics and interact semantic and spatial context through shared attention to achieve a stronger visual representation.
    \item We introduce semantic and spatial alignment training targets that route language supervision exclusively through the {\sem} tokens and uses projector-based spatial alignment as a lightweight anchor, preventing the semantic--spatial interference and enabling cooperative representation learning.
    \item We validate SdLIP on a broad evaluation covering dense prediction, general VQA, spatial intelligence, and robotic intelligence, showing that one encoder can simultaneously deliver SSL-level spatial representation and CLIP-level semantic capability.
\end{itemize}

%% file: contents/1_related_works.tex
\section{Related Works}
\label{sec:related_works}

\noindent \textbf{Visual Representation Learning.}
Visual representation learning has developed along two largely separate paradigms. Image-only self-supervised learning (SSL) learns from the structure of the image itself, through contrastive instance discrimination~\cite{he2020momentum,caron2021emerging,chen2020simple,chen2020big}, masked image modeling~\cite{bao2021beit,he2022masked,zhou2021ibot,yang2026pursuit}, or self-distillation at scale~\cite{fu2026vision,oquab2023dinov2,simeoni2025dinov3}, and produces features with strong spatial and fine-grained representation that dominate vision-centric tasks such as depth estimation and segmentation. Contrastive language--image pretraining~\cite{zhai2023sigmoid,xu2024demystifying} instead aligns images with text at the global level, producing semantically rich, language-ready representations that have become the default vision encoders of MLLMs. Some works try to obtain both capabilities in one model: SLIP~\cite{mu2022slip} adds SSL losses alongside contrastive training, SigLIP2~\cite{tschannen2025siglip} introduces dense SSL objectives to the final stage of contrastive pretraining, captioning-based pretraining~\cite{tschannen2023image,wan2024locca} replaces contrastive supervision with autoregressive text prediction, WebSSL~\cite{fan2025scaling} scales pure visual SSL to web data, and PE~\cite{bolya2026perception} combines contrastive and distillation objectives but ultimately ships separate spatial and semantic models. All of these approaches force spatial and semantic supervision onto the same set of tokens, and therefore end up trading one capability against the other. SdLIP instead decouples the two at the token level: a small set of {\sem} tokens absorbs semantic information by semantic alignment while the {\spa} tokens are preserved by spatial alignment, so both capabilities coexist in a single encoder.

\medskip
\noindent \textbf{Multimodal Intelligence.}
MLLMs typically connect a language-aligned vision encoder, such as SigLIP2~\cite{tschannen2025siglip}, to an LLM through a cross-modal connector. LLaVA~\cite{liu2023visual} introduces a simple linear projection with visual instruction tuning to transform a pre-trained LLM into an MLLM. Subsequent works further scale backbones and training data, achieving strong general-purpose multimodal understanding~\cite{bai2023qwenvl,zhu2025internvl3,bai2025qwen3vl,guo2025seed1,tong2024cambrian}. However, they mainly focus on the general-purpose multimodal understanding capability  and their spatial capability is fundamentally limited by the visual representation in vision encoders. Instead, SdLIP improves the representation itself by decoupling semantic and spatial information across separate token sets, providing a stronger visual representation for MLLMs.

\medskip
\noindent \textbf{Spatial Intelligence.}
MLLMs~\cite{liu2023visual,bai2023qwenvl,zhu2025internvl3,bai2025qwen3vl,guo2025seed1,hou2026dvd,liu2026drivepi} have achieved strong performance in general visual question answering, yet systematic studies show that their CLIP-style vision encoders are a bottleneck for spatially grounded understanding~\cite{tong2024cambrian}. To validate the spatial capability of MLLMs, some methods propose a series of benchmarks~\cite{yang2025thinking,yang2026mmsi,fu2024blink,ma20253dsrbench,du2024embspatial,li2026viewspatial,yin2025spatial}. These benchmarks reveal the limitations of existing MLLMs in spatial tasks. Some methods~\cite{li2026geothinkerF,li2026egothinker,yang2026cambrianp,cai2026scaling,yang2026cambrian} enhance the spatial capability of MLLMs from different points of views. SenseNova-SI~\cite{cai2026scaling} and Cambrian-S~\cite{yang2026cambrian} scale up spatially annotated training data and demonstrate substantial gains. VLM-3R~\cite{fan2026vlm} introduces geometric features of VGGT~\cite{wang2025vggt,wang2026vggt} to enhance multimodal features. These efforts improve spatial intelligence from the data side and additional geometric features while leaving the vision encoder untouched. However, visual representations are the foundation of spatial intelligence. Therefore, SdLIP aims to refine the visual representation itself. This leads to stronger models when the same spatial fine-tuning data is applied.

\medskip
\noindent \textbf{Robotic Intelligence.}
Vision--language--action (VLA) models~\cite{black2024pi_0,intelligence2025pi05,kim2024openvla,liu2026streampi,lu2026faster,zheng2026x,yuan2026qwen,wu2026pragmatic,lipman2022flow,lu2026tilde} extend MLLMs with action prediction for robotic control. RT-2~\cite{brohan2023rt} co-fine-tunes a large MLLM on robot trajectories, OpenVLA~\cite{kim2024openvla} and the $\pi$ family~\cite{black2024pi_0,intelligence2025pi05} introduces flow-based action expert and scales flow-based action generation to open-world tasks. Despite their architectural diversity, these models inherit the CLIP-style encoder of their MLLM backbone, whose representations are optimized for semantic alignment rather than spatial precision. SpatialVLA~\cite{qu2025spatialvla} injects spatially aware training data into the policy, and X-VLA~\cite{zheng2026x} scales cross-embodiment training, but the underlying visual representation remains unchanged. Our work takes the orthogonal direction of upgrading the vision encoder itself: with SdLIP as the vision backbone, a standard VLA recipe already improves manipulation success on LIBERO~\cite{liu2023libero} and CALVIN~\cite{mees2022calvin}, indicating that better visual representations translate directly into better physical intelligence.

%% file: contents/2_methods.tex
\section{SdLIP}
\label{sec:methods}

\subsection{Overview}
\label{sec:method:overview}

\begin{figure*}[t!]
\centering
\includegraphics[width=0.99\linewidth]{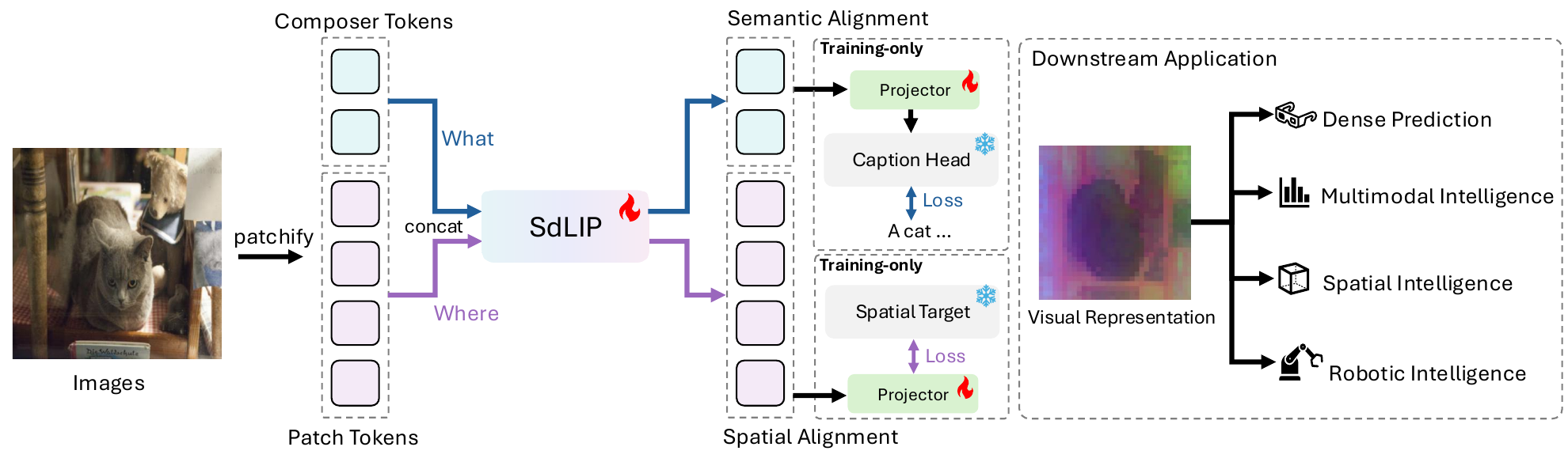}
\caption{
\textbf{Overview of SdLIP.} Patch embeddings of the input image serve as {\spa} tokens (\emph{where}), and are concatenated with a small set of learnable {\sem} tokens (\emph{what}). Two token sets are processed jointly by the SSL-pretrained transformer backbone. During pre-training, the {\sem} tokens are routed through a trainable projector into a frozen caption head for semantic alignment with language, while the {\spa} tokens are routed through a separate trainable projector and aligned to a frozen spatial target. The frozen encoder is then transferred to dense prediction, multimodal, spatial, and robotic intelligence.
}
\label{fig_framework}
\end{figure*}

Our goal is to pre-train a single vision encoder that simultaneously provides SSL-level spatial representation and CLIP-level semantic representation. To fully unleash the advantage of SSL models, we organize visual learning as a pyramid: large-scale image-only self-supervision first establishes spatial representations, vision--language alignment then acquires semantics on top of this foundation. As illustrated in Figure~\ref{fig_framework}, SdLIP decouples the output of a Vision Transformer~\cite{dosovitskiy2020image} into a full set of {\spa} tokens and a small set of learnable {\sem} tokens, and trains them with two complementary objectives: semantic alignment using caption supervision routed exclusively through the {\sem} tokens, and spatial alignment using a shallow projector maintain the spatial capability compared to the frozen spatial target.

\subsection{Decoupled Visual Tokens}
\label{sec:method:tokens}

Prior attempts to unify contrastive and self-supervised pre-training attach both objectives to the same set of tokens~\cite{mu2022slip,tschannen2025siglip}. However, language supervision usually encourage models to aggregate global and category-level semantic representation, whereas spatial supervision rewards local and object-level representation. Therefore, the shared representation is pulled in conflicting directions and one capability is inevitably sacrificed. SdLIP therefore decouples the two capabilities at the token level to achieve better spatial and semantic representation without multiple vision encoder.

Concretely, SdLIP builds on a pre-trained SSL ViT backbone~\cite{dosovitskiy2020image} initialized from DINOv3~\cite{simeoni2025dinov3}. Given an input image, the backbone first produces $N$ patch embeddings together with a class token. We treat these tokens as the {{\spa} tokens} $\mathbf{Z}^{(0)} = [\mathbf{z}_1, \dots, \mathbf{z}_N] \in \mathbb{R}^{N \times D}$, and additionally introduce a small set of $K$ learnable {{\sem} tokens} $\mathbf{S}^{(0)} = [\mathbf{s}_1, \dots, \mathbf{s}_K] \in \mathbb{R}^{K \times D}$ , initialized from the class token embedding so that they start from a global semantic summary of the image. The two token sets are concatenated and processed jointly by all $L$ transformer layers:
\begin{equation}
    [\tilde{\mathbf{Z}}^{(\ell)}; \tilde{\mathbf{S}}^{(\ell)}] = F_\ell\big([\mathbf{Z}^{(\ell-1)}; \mathbf{S}^{(\ell-1)}]\big), \quad \ell = 1, \dots, L,
    \label{eq:shared_attn}
\end{equation}
where $F_\ell$ denotes the $\ell$-th transformer block and the two token sets interact through the shared self-attention operator~\cite{vaswani2017attention}. The design does not introduce additional network parameters and only adds $K$ extra tokens, which is negligible compared with the hundreds of {\spa} tokens. Since the {\sem} tokens attend to all {\spa} tokens at every layer, they progressively aggregate and compress the semantic content of the image, while the {\spa} tokens can further extract spatial information with additional {\sem} tokens. The final outputs are split into {\spa} tokens $\mathbf{Z} \in \mathbb{R}^{N \times D}$ and {\sem} tokens $\mathbf{S} \in \mathbb{R}^{K \times D}$, which serve complementary roles: $\mathbf{Z}$ provides dense, location-aware features for vision-centric tasks, while $\mathbf{S}$ provides a compact, language-aligned summary for multimodal tasks.

Since language supervision is later applied only to $\mathbf{S}$ and the shared attention operator lets $\mathbf{S}$ attend semantic information in the transformers layers, it may pull the {\spa} tokens away from their spatial optimum. To address it, we decouple the semantic and spatial training based on spatial and {\sem} tokens.

\subsection{Semantic and Spatial Alignment}
\label{sec:method:align}

Decoupled tokens remove the interference, but each token set still requires appropriate supervision. Since the backbone continues to be optimized during alignment, the {\sem} tokens need to be grounded in language, and the {\spa} tokens trained by billion images should be explicitly maintained during image-language pre-training.

\noindent\textbf{Aligning {\sem} tokens via captioning.} We align the {\sem} tokens to language through generative captioning supervision. The {\sem} tokens are mapped by a lightweight projector $g$ (a two-layer MLP) into the embedding space of a caption head (frozen Qwen3-0.6B~\cite{yang2025qwen3}), and serve as visual prefixes for caption prediction:
\begin{equation}
    \mathcal{L}_{\mathrm{cap}} = -\sum_{t=1}^{T} \log p_{\phi}\big(y_t \mid y_{<t},\, g(\mathbf{S})\big),
    \label{eq:cap}
\end{equation}
where $y$ is the image caption and $\phi$ denotes the frozen caption head, so the caption head acts purely as a fixed language prior. Compared with contrastive alignment, captioning provides denser and more compositional semantic supervision.

\noindent\textbf{Aligning {\spa} tokens via spatial alignment.} To prevent semantic supervision from destroying spatial representations during pre-training, we anchor the {\spa} tokens to the frozen pre-trained SSL model. The {\spa} tokens are projected by a two-layer MLP $h$ and aligned to the final-layer features $\mathbf{Z}^{\ast}$ of a frozen DINOv3 teacher with an $\ell_1$ objective:
\begin{equation}
    \mathcal{L}_{\mathrm{spa}} = \frac{1}{N} \sum_{i=1}^{N} \big\| h(\mathbf{z}_i) - \mathbf{z}^{\ast}_i \big\|_1.
    \label{eq:spa}
\end{equation}
Crucially, the $\ell_1$ constraint acts only on the projected features $h(\mathbf{z}_i)$ and does not force $\mathbf{z}_i$ to replicate $\mathbf{z}^{\ast}_i$. The projector therefore provides a lightweight spatial anchor rather than a feature-copying constraint. This flexibility is essential to our decoupled design: through shared attention, {\sem} tokens can further reorganize the {\spa} tokens with language-aligned context, allowing the spatial representation to surpass rather than merely match that of the SSL teacher.
The overall pre-training objective combines the two terms:
\begin{equation}
    \mathcal{L} = \mathcal{L}_{\mathrm{cap}} + \, \mathcal{L}_{\mathrm{spa}},
    \label{eq:total}
\end{equation}
where $\mathcal{L}_{\mathrm{cap}}$ and $\mathcal{L}_{\mathrm{spa}}$ are semantic alignment loss and spatial alignment loss, respectively. These two objectives act on disjoint direct targets but cooperate through shared attention: $\mathcal{L}_{\mathrm{cap}}$ aligns $\mathbf{S}$ with language, $\mathcal{L}_{\mathrm{spa}}$ anchors projected spatial features, and {\sem} tokens further organize $\mathbf{Z}$.

\subsection{Downstream Transfer with Frozen Encoders}
\label{sec:method:downstream}

A vision foundation model should serve diverse downstream tasks without per-task retraining of the backbone. We therefore keep the SdLIP encoder frozen in all downstream uses and adapt only task-specific components (e.g., linear layers for vision-centric tasks and action experts for robotic intelligence), which also makes each evaluation a direct probe of representation quality.

For vision-centric dense prediction, we attach a linear layer on top of the {\spa} tokens $\mathbf{Z}$ for relative depth estimation and semantic segmentation, following the standard DINOv3 evaluation protocol. For multimodal understanding, we concatenate the semantic and {\spa} tokens, project them into the language embedding space, and feed them to an LLM following the Cambrian-1 recipe~\cite{tong2024cambrian}. In this combination, the {\sem} tokens provide a compact aligned summary while the {\spa} tokens supply fine-grained detail that CLIP-style encoders lack. Spatial intelligence models are obtained by supervised fine-tuning on spatial fine-tuning data~\cite{cai2026scaling} based on the trained MLLM. For robotic intelligence, the trained MLLM serves as the vision--language--action backbone with the vision encoder frozen throughout for robotic intelligence. We also introduce the flow-matching action expert~\cite{intelligence2025pi05} to generate action chunks. With the frozen vision encoder and same training settings any performance gain in control success is directly attributable to the visual representation itself. More details are included in the supplemental details.

%% file: contents/3_exps.tex
\section{Experiments}
\label{sec:experiments}

\subsection{Experimental Setup}
\label{sec:exp:setup}

\begin{table*}[t]
    \centering
    \caption{\textbf{Comparison with other methods on VSI-Bench.} Detailed comparison on the eight question types of VSI-Bench, covering appearance order (Obj.\ Appear.), absolute distance (Abs.\ Dist.), counting (Obj.\ Count.), relative distance (Rel.\ Dist.), object size (Obj.\ Size), room size, route planning, and relative direction (Rel.\ Dir.). SdLIP$_{\mathrm{Qwen3-8B}}$ is trained on 8M spaital fine-tuning data.}
    \label{tab:vsibench_sota}
    \small
    \resizebox{1.0\linewidth}{!}{
    \setlength{\tabcolsep}{10pt}
    \begin{tabular}{l|c|cccccccc}
        \toprule
        Method & Avg. & Obj.\ Appear. & Abs.\ Dist. & Obj.\ Count. & Rel.\ Dist. & Obj.\ Size & Room Size & Route & Rel.\ Dir. \\
        \midrule
        Qwen2.5-VL-7B-Instruct~\cite{bai2025qwen25vl} & 32.7 & 29.4 & 19.4 & 34.5 & 32.8 & 47.6 & 40.8 & 32.5 & 24.5 \\
        SpaceR-7B~\cite{ouyang2025spacer} & 43.5 & 45.6 & 28.6 & 61.9 & 38.2 & 60.9 & 35.2 & 31.4 & 46.0 \\
        ViLaSR-7B~\cite{wu2026reinforcing} & 45.4 & 49.2 & 34.4 & 63.5 & 48.9 & 60.6 & 30.9 & 30.4 & 45.2 \\
        VLM-3R-7B~\cite{fan2026vlm} & 60.9 & 40.1 & 49.4 & 70.2 & 65.4 & 69.2 & 67.1 & \textbf{45.4} & 80.5 \\
        VST-7B-SFT~\cite{yang2026visual} & 60.6 & 65.2 & 44.4 & 72.0 & 59.7 & 74.3 & 68.3 & 44.9 & 55.8 \\
        SenseNova-SI$_{\mathrm{Qwen3-VL-8B}}$~\cite{cai2026scaling} & 64.8 & 71.5 & 48.7 & 71.4 & 65.5 & 76.0 & 69.5 & 43.8 & 72.2 \\
        \midrule
        \rowcolor{blue!10} SdLIP$_{\mathrm{Qwen3-8B}}$ (ours) & \textbf{71.4} & \textbf{81.6} & \textbf{60.8} & \textbf{72.8} & \textbf{74.4} & \textbf{78.9} & \textbf{75.0} & 43.8 & \textbf{83.9} \\
        \bottomrule
    \end{tabular}
    }
\end{table*}

\begin{table*}[t]
    \centering
    \caption{\textbf{Comparison with other methods on spatial intelligence benchmarks.} Open-source general and spatial-specialized MLLMs on eight spatial benchmarks. SdLIP$_{\mathrm{Qwen3-8B}}$ is trained on 8M spaital fine-tuning data.}
    \label{tab:spatial_sota}
    \small
    \resizebox{1.0\linewidth}{!}{
    \setlength{\tabcolsep}{10pt}
    \begin{tabular}{l |c| cccccccc}
        \toprule
        Method & Avg. & VSI & 3DSR & EmbSpatial & MMSI & MindCube & ViewSpatial & BLINK & SITE \\
        \midrule
        \multicolumn{10}{l}{\textit{Open-source general models}} \\
        Bagel-7B-MoT~\cite{deng2025emerging} & 45.3 & 31.4 & 50.2 & 73.1 & 31.0 & 34.7 & 41.3 & 63.6 & 37.0 \\
        Qwen2.5-VL-7B-Instruct~\cite{bai2025qwen25vl} & 43.1 & 32.3 & 47.5 & 71.8 & 26.8 & 36.0 & 36.9 & 55.9 & 37.6 \\
        Qwen3-VL-8B-Instruct~\cite{bai2025qwen3vl} & 50.6 & 57.9 & 53.9 & 77.7 & 31.1 & 29.4 & 42.2 & \textbf{66.7} & \textbf{45.8} \\
        InternVL3-8B~\cite{zhu2025internvl3} & 45.7 & 42.1 & 44.3 & \textbf{76.3} & 28.0 & 41.5 & 38.7 & 53.5 & 41.1 \\
        \midrule
        \multicolumn{10}{l}{\textit{Open-source spatial models}} \\
        SpaceR-7B~\cite{ouyang2025spacer} & 41.8 & 41.6 & 40.5 & 66.9 & 27.4 & 38.0 & 35.9 & 49.6 & 34.3 \\
        ViLaSR-7B~\cite{wu2026reinforcing} & 43.7 & 44.6 & 46.6 & 67.3 & 30.2 & 35.1 & 35.7 & 51.4 & 38.7 \\
        VST-7B-SFT~\cite{yang2026visual} & 50.8 & 55.5 & 53.1 & 73.7 & 32.5 & 39.7 & 50.5 & 61.9 & 39.7 \\
        Cambrian-S-7B~\cite{yang2026cambrian} & 45.1 & 62.9 & 45.0 & 72.8 & 27.1 & 37.9 & 41.3 & 37.9 & 36.1 \\
        SenseNova-SI$_{\mathrm{Qwen3-VL-8B}}$~\cite{cai2026scaling} & 58.1 & 64.8 & 53.2 & 72.5 & 38.1 & 73.8 & 51.2 & 61.9 & 49.6 \\
        \midrule
        \rowcolor{blue!10} SdLIP$_{\mathrm{Qwen3-8B}}$ (ours) & \textbf{59.4} & \textbf{71.4} & \textbf{54.9} & 71.6 & \textbf{38.2} & \textbf{92.9} & \textbf{59.6} & 54.1 & 33.0 \\
        \bottomrule
    \end{tabular}
    }
\end{table*}

\begin{table*}[t]
    \centering
    \caption{\textbf{Comparison of different vision encoders on spatial intelligence.} All models share the same MLLM recipe and 800K spatial fine-tuning data.}
    \label{tab:spatial}
    \small
    \resizebox{1.0\linewidth}{!}{
    \setlength{\tabcolsep}{10pt}
    \begin{tabular}{l |c| cccccccc}
        \toprule
        Method & Avg. & VSI & 3DSR & EmbSpatial & MMSI & MindCube & ViewSpatial & BLINK & SITE \\
        \midrule
        SigLIP2~\cite{tschannen2025siglip} & 45.7 & 51.2 & 47.0 & 67.2 & 35.0 & 52.0 & 46.6 & 43.5 & 23.0 \\
        DINOv3~\cite{simeoni2025dinov3} & 48.6 & 54.9 & 49.0 & 65.9 & 34.8 & 65.4 & 52.5 & 44.2 & 22.2 \\
        WebSSL~\cite{fan2025scaling} & 46.8 & 53.7 & 48.4 & 67.4 & 35.7 & 52.4 & 48.1 & 43.7 & 24.7 \\
        \rowcolor{blue!10} SdLIP (ours) & \textbf{53.6} & \textbf{61.1} & \textbf{52.4} & \textbf{73.6} & \textbf{38.6} & \textbf{67.3} & \textbf{54.0} & \textbf{53.0} & \textbf{28.9} \\
        \bottomrule
    \end{tabular}
    }
\end{table*}

\begin{table*}[t]
    \centering
    \caption{\textbf{General multimodal understanding.} All encoders are frozen and evaluated under the same Cambrian-1 post-training recipe with a Qwen3-8B LLM. Benchmarks are grouped into four categories.}
    \resizebox{1.0\linewidth}{!}{
    \label{tab:vqa}
    \footnotesize
    \setlength{\tabcolsep}{5pt}
    \renewcommand{\arraystretch}{1.0}
    \begin{tabular}{l cccccc cccc cccc ccccc}
        \toprule
        & & \multicolumn{6}{c}{General} & \multicolumn{4}{c}{Knowledge} & \multicolumn{4}{c}{OCR \& Chart} & \multicolumn{4}{c}{Vision-Centric} \\
        \cmidrule(lr){3-8} \cmidrule(lr){9-12} \cmidrule(lr){13-16} \cmidrule(lr){17-20}
        Method
        & \rotatebox{90}{Avg.} & \rotatebox{90}{MME-P} & \rotatebox{90}{SEED} & \rotatebox{90}{MMB-EN} & \rotatebox{90}{GQA} & \rotatebox{90}{POPE} & \rotatebox{90}{MMStar}
        & \rotatebox{90}{MMMU} & \rotatebox{90}{MathVista} & \rotatebox{90}{AI2D} & \rotatebox{90}{SQA}
        & \rotatebox{90}{ChartQA} & \rotatebox{90}{TextVQA} & \rotatebox{90}{OCRBench} & \rotatebox{90}{DocVQA}
        & \rotatebox{90}{MMVP} & \rotatebox{90}{RealWorldQA} & \rotatebox{90}{CV-Bench 2D} & \rotatebox{90}{CV-Bench 3D}
        \\
        \midrule
        SigLIP2~\cite{tschannen2025siglip} & \textbf{59.3} & 1519.3 & 72.3 & \textbf{81.6} & 63.5 & 85.9 & 45.0 & 45.6 & 38.9 & 73.9 & 78.6 & \textbf{35.3} & \textbf{62.1} & \textbf{43.1} & \textbf{29.9} & 36.7 & 55.4 & \textbf{73.0} & 70.3 \\
        DINOv3~\cite{simeoni2025dinov3} & 54.4 & \textbf{1550.5} & 72.5 & 73.2 & 64.2 & 87.2 & 40.9 & 43.7 & 22.7 & 73.5 & 73.6 & 20.9 & 53.5 & 24.1 & 16.6 & 41.3 & \textbf{58.0} & 68.2 & 67.8 \\
        WebSSL~\cite{fan2025scaling} & 49.6 & 1445.8 & 69.6 & 73.2 & 61.4 & 85.3 & 37.3 & \textbf{46.7} & 25.4 & 68.1 & 73.1 & 14.0 & 49.1 & 5.6 & 12.6 & 37.3 & 55.8 & 51.9 & 53.4 \\
        \rowcolor{blue!10} SdLIP (ours) & 59.0 & 1540.8 & \textbf{73.5} & 78.6 & \textbf{64.6} & \textbf{87.6} & \textbf{49.3} & 42.4 & 39.6 & \textbf{75.2} & \textbf{79.7} & 33.7 & 57.9 & 34.2 & 20.7 & \textbf{46.7} & 57.7 & 70.4 & \textbf{73.5} \\
        \bottomrule
    \end{tabular}
    }
\end{table*}

\begin{table*}[!t]
    \centering
    \caption{\textbf{Robotic intelligence.} Left: average success rate (\%) on the four LIBERO suites over multiple evaluation seeds. Right: average number of consecutively completed tasks on CALVIN long-horizon evaluation. All VLAs share the same architecture and training recipe and only the frozen vision encoder differs.}
    \label{tab:vla}
    \small
    \begin{minipage}[t]{0.44\linewidth}
        \centering
        \resizebox{\linewidth}{!}{
        \begin{tabular}{l cccc |c}
            \toprule
            LIBERO & Spatial & Object & Goal & Long & Avg. \\
            \midrule
            SigLIP2~\cite{tschannen2025siglip} & 90.2 & 98.6 & 89.8 & 73.6 & 88.1 \\
            DINOv3~\cite{simeoni2025dinov3} & 91.2 & 97.6 & 90.6 & 82.8 & 90.6 \\
            WebSSL~\cite{fan2025scaling} & 91.8 & 97.0 & 94.0 & 78.6 & 90.4 \\
            \rowcolor{blue!10} SdLIP (ours) & \textbf{93.8} & \textbf{99.0} & \textbf{94.6} & \textbf{85.6} & \textbf{93.3} \\
            \bottomrule
        \end{tabular}
        }
    \end{minipage}
    \hfill
    \begin{minipage}[t]{0.55\linewidth}
        \centering
        \resizebox{\linewidth}{!}{
        \begin{tabular}{l ccccc |c}
            \toprule
            CALVIN & Task 1 & Task 2 & Task 3 & Task 4 & Task 5 & Avg.\ Len \\
            \midrule
            SigLIP2~\cite{tschannen2025siglip} & 93.2 & 82.0 & 71.6 & 63.1 & 52.1 & 3.62 \\
            DINOv3~\cite{simeoni2025dinov3} & \textbf{95.1} & 84.7 & 74.2 & 63.7 & 53.2 & 3.71\\ 
            WebSSL~\cite{fan2025scaling} & 83.6 & 71.4 & 61.2 & 52.5 & 42.0 & 3.11\\
            \rowcolor{blue!10} SdLIP (ours) & 93.6 & \textbf{85.0} & \textbf{76.3} & \textbf{69.1} & \textbf{61.5} & \textbf{3.86}\\
            \bottomrule
        \end{tabular}
        }
    \end{minipage}
\end{table*}

\noindent\textbf{Pre-training details.}
We initialize the SdLIP backbone from DINOv3-L~\cite{simeoni2025dinov3} pre-trained on LVD-1689M~\cite{simeoni2025dinov3}, and attach $K{=}32$ learnable {\sem} tokens to the $256$ {\spa} tokens ($16{\times}16$ patches at $256{\times}256$ resolution). For pre-training, we collect 200M image--caption pairs from Recap-DataComp-1B~\cite{gadre2023datacomp,li2024if}, BLIP3o-Long-Caption~\cite{chen2025blip3,chen2025blip3o}, and BLIP3o-OCR~\cite{chen2025blip3,chen2025blip3o}. We use learning rates of $1{\times}10^{-3}$ and $1{\times}10^{-4}$ for the newly introduced {\sem} tokens and the backbone parameters, respectively. We pre-train SdLIP with a batch size of 8192 using the AdamW optimizer~\cite{loshchilov2017decoupled}.

\medskip
\noindent\textbf{Downstream evaluation and datasets.}
We validate all pre-trained vision encoders under identical post-training settings and evaluation protocols, with the vision encoder kept frozen throughout, so that performance differences directly reflect representation quality. For vision-centric dense prediction, we train linear heads on the {\spa} tokens and evaluate semantic segmentation on ADE20K~\cite{zhou2019semantic} and PASCAL VOC~\cite{everingham2010pascal}, and relative depth estimation on KITTI~\cite{geiger2012we} and NYUv2~\cite{silberman2012indoor}. Specifically, we train different methods on the training splits of ADE20K~\cite{zhou2019semantic} and PASCAL VOC~\cite{everingham2010pascal} for semantic segmentation task. For depth estimation, we follow Depth Anything~\cite{yang2024depth,yang2024depthv2} and train these methods on synthetic datasets~\cite{roberts2021hypersim,wang2020tartanair,tosi2021smd,cabon2020virtual} and validate on KITTI~\cite{geiger2012we} and NYUv2~\cite{silberman2012indoor}. For multimodal understanding, we follow the Cambrian-1 recipe~\cite{tong2024cambrian} with a Qwen3-8B LLM~\cite{yang2025qwen3}, and evaluate on 18 VQA benchmarks~\cite{fu2026mme,ge2023planting,liu2024mmbench,hudson2019gqa,li2023evaluating,chen2024we,yue2024mmmu,lu2024mathvista,hiippala2021ai2d,lu2022learn,masry2022chartqa,singh2019towards,liu2024ocrbench,mathew2021docvqa,tong2024eyes,realworldqa2024,tong2024cambrian} in four categories: General, Knowledge, OCR \& Chart, and Vision-Centric. For spatial intelligence, we further fine-tune the MLLM on spatial VQA data~\cite{cai2026scaling} and evaluate on 8 benchmarks~\cite{yang2025thinking,ma20253dsrbench,du2024embspatial,yang2026mmsi,yin2025spatial,li2026viewspatial,fu2024blink,wang2025site}. For robotic manipulation, we train VLA models based on previous trained MLLMs and evaluate on LIBERO~\cite{liu2023libero} and CALVIN~\cite{mees2022calvin}.

\subsection{Results}
\label{sec:exp:overview}

We evaluate SdLIP along four axes: vision-centric dense prediction, general multimodal understanding, spatial intelligence, and robotic intelligence. Existing encoders occupy opposite corners: SigLIP2 leads on general multimodal understanding but trails far behind on vision-centric, spatial, and robotic tasks, while DINOv3 shows the reverse profile. SdLIP is the only encoder that matches or surpasses the strongest paradigm on every axis, and it outperforms both on vision-centric prediction, spatial intelligence, and robotic intelligence.

\noindent\textbf{Spatial intelligence.}
The advantage of decoupled representation becomes more pronounced where space matters. As shown in Table~\ref{tab:spatial_sota}, SdLIP with 8M spatial fine-tuning data~\cite{cai2026scaling} achieves the best average over the eight spatial-intelligence benchmarks among all compared models (59.4) and surpasses the strongest general open-source MLLM, Qwen3-VL-8B (50.6), spatial-specialized models such as VST-7B~\cite{yang2026visual} (50.8) and Cambrian-S-7B~\cite{yang2026cambrian} (45.1), and SenseNova-SI~\cite{cai2026scaling} (58.1), which is trained with substantially larger spatial data. Under the controlled setting where all models share the same MLLM recipe and 800K spatial fine-tuning data~\cite{cai2026scaling} (Table~\ref{tab:spatial}), SdLIP outperforms SigLIP2~\cite{tschannen2025siglip} and DINOv3~\cite{simeoni2025dinov3} by clear margins (53.6 vs.\ 45.7 and 48.6), confirming that the improvement stems from the representation rather than the training recipe.
Table~\ref{tab:vsibench_sota} further illustrates detailed results on VSI-Bench~\cite{yang2025thinking}. SdLIP achieves the best overall score (71.4) and leads on seven of the eight question types. This fine-grained pattern indicates that decoupled tokens deliver both the semantic information needed for recognition-heavy questions and the metric spatial precision that previous MLLMs lack.

\noindent\textbf{General multimodal understanding.}
We then explore whether the decoupled {\sem} tokens deliver CLIP-level semantics with LLM. As reported in Table~\ref{tab:vqa}, SdLIP-based MLLM matches SigLIP2 on average over the 18 benchmarks (59.0 vs.\ 59.3), while clearly surpassing DINOv3~\cite{simeoni2025dinov3} and WebSSL~\cite{fan2025scaling}. This indicates that the decoupled {\sem} tokens capture language-aligned semantics almost as effectively as a dedicated CLIP-style encoder, instead of merely interpolating between the two paradigms.

\begin{table*}[!t]
    \centering
    \begin{minipage}[t]{0.42\linewidth}
        \centering
        \caption{\textbf{Semantic segmentation results.} Semantic segmentation (mIoU) on ADE20K and PASCAL VOC with linear probe on frozen encoders.}
        \label{tab:dense_seg}
        \small
        \setlength{\tabcolsep}{8pt}
        \begin{tabular}{l cc}
            \toprule
            Method & ADE20K (mIoU) & VOC (mIoU) \\
            \midrule
            SigLIP2~\cite{tschannen2025siglip} & 39.4 & 72.7 \\
            DINOv3~\cite{simeoni2025dinov3} & 50.6 & 83.3 \\
            WebSSL~\cite{fan2025scaling} & 42.2 & 77.2 \\
            \rowcolor{blue!10} SdLIP (ours) & \textbf{51.0} & \textbf{84.5} \\
            \bottomrule
        \end{tabular}
    \end{minipage}
    \hfill
    \begin{minipage}[t]{0.56\linewidth}
        \centering
        \caption{\textbf{Depth estimation results.} Relative depth estimation (AbsRel and $\delta_1$) on KITTI and NYUv2 with linear probe on frozen encoders.}
        \label{tab:dense_depth}
        \small
        \setlength{\tabcolsep}{6pt}
        \begin{tabular}{l cc cc}
            \toprule
            & \multicolumn{2}{c}{KITTI} & \multicolumn{2}{c}{NYUv2} \\
            \cmidrule(lr){2-3} \cmidrule(lr){4-5}
            Method & AbsRel$\downarrow$ & $\delta_1$$\uparrow$ & AbsRel$\downarrow$ & $\delta_1$$\uparrow$ \\
            \midrule
            SigLIP2~\cite{tschannen2025siglip} & 0.213 & 63.3 & 0.179 & 72.5 \\
            DINOv3~\cite{simeoni2025dinov3} & 0.139 & 81.7 & 0.115 & 87.9 \\
            WebSSL~\cite{fan2025scaling} & 0.144 & 81.0 & \textbf{0.110} & \textbf{89.2} \\
            \rowcolor{blue!10} SdLIP (ours) & \textbf{0.127} & \textbf{84.7} & 0.114 & 88.1 \\
            \bottomrule
        \end{tabular}
    \end{minipage}
\end{table*}

\noindent\textbf{Robotic intelligence.}
Given trained MLLMs, we test whether better representations transfer to physical action. As reported in Table~\ref{tab:vla}, SdLIP achieves the best average success rate on LIBERO~\cite{liu2023libero} (93.3\% vs.\ 88.1\% for SigLIP2~\cite{tschannen2025siglip} and 90.6\% for DINOv3~\cite{simeoni2025dinov3}), with the largest gain on the long-horizon suite (85.6\% vs.\ 73.6\% and 82.8\%), where accurate spatial grounding and temporally extended reasoning are most demanded. On CALVIN~\cite{mees2022calvin}, SdLIP completes 3.86 consecutive tasks on average, compared with 3.62 for SigLIP2~\cite{tschannen2025siglip} and 3.71 for DINOv3~\cite{simeoni2025dinov3}, and the margin widens on the harder subtasks (61.5 vs.\ 52.1 and 53.2 on Task 5). Since the vision encoder remains frozen and every other component is shared, these gains are directly attributable to the visual representation, demonstrating that SdLIP yields better representation for physical intelligence than other paradigms.

\noindent\textbf{Vision-centric dense prediction.}
We examine whether semantic alignment erodes the spatial representation, which is the failure mode of prior joint-training approaches. As shown in Tables~\ref{tab:dense_seg} and~\ref{tab:dense_depth}, SdLIP surpasses the dense-prediction results of DINOv3~\cite{simeoni2025dinov3}. SdLIP improves segmentation by 0.4 mIoU on ADE20K~\cite{zhou2019semantic} and 1.2 mIoU on VOC~\cite{everingham2010pascal}, and reduces KITTI~\cite{geiger2012we} depth error from 0.139 to 0.127 AbsRel. Exceeding the teacher is possible because spatial alignment only uses a shallow projector to decode the frozen teacher's features, which sets a lower bound on spatial information rather than copying the teacher, leaving caption supervision free to further organize the representation. In contrast, SigLIP2~\cite{tschannen2025siglip} lags far behind the SSL encoders despite being the default choice of MLLMs, and WebSSL~\cite{fan2025scaling} remains behind DINOv3~\cite{simeoni2025dinov3} even after web-scale training. This demonstrates that SdLIP strengthens rather than compromises the spatial representation when acquiring semantic alignment.

Overall, the four evaluations demonstrate a consistent phenomenon: SdLIP exceeds SSL backbone on the vision-centric tasks it excels at (Tables~\ref{tab:dense_seg} and~\ref{tab:dense_depth}), matches the contrastive paradigm on general multimodal understanding (Table~\ref{tab:vqa}), and outperforms other vision encoders most on spatial intelligence and robotic intelligence, suggesting that the ``what'' and the ``where'' are learned as decoupled token sets within a single encoder.

\noindent\textbf{Computational cost and parameter size.}
We further compare the parameter size and computation cost of different vision encoders in Table~\ref{tab:cost}. WebSSL~\cite{fan2025scaling} incurs the highest computational cost, due to its use of a patch size of 14. In contrast, SdLIP only introduces negligible additional parameter size and computational cost compared to DINOv3~\cite{simeoni2025dinov3} and SigLIP2~\cite{tschannen2025siglip}. These results demonstrate the effectiveness of SdLIP in achieving superior performance while maintaining comparable computational cost and parameter size.

\begin{table}[t]
    \centering
    \caption{\textbf{Computation and parameter size comparison of different encoders.} SigLIP2, DINOv3, and SdLIP use a patch size of 16. WebSSL uses a patch size of 14.}
    \label{tab:cost}
    \small
    \setlength{\tabcolsep}{15pt}
    \begin{tabular}{l ccc}
        \toprule
        Method & Parameters (M) & Resolution & GFLOPs \\
        \midrule
        SigLIP2~\cite{tschannen2025siglip} & 303.4 & 256$\times$256 & 161.5\\
        DINOv3~\cite{simeoni2025dinov3} & 303.1 & 256$\times$256 & 164.7 \\
        WebSSL~\cite{fan2025scaling} & 303.7 & 256$\times$256 & 207.3 \\
        \rowcolor{blue!10}
        SdLIP (ours) & 303.2 & 256$\times$256 & 185.8 \\
        \midrule
        SigLIP2~\cite{tschannen2025siglip} & 303.4 & 512$\times$512 & 723.2 \\
        DINOv3~\cite{simeoni2025dinov3} & 303.1 & 512$\times$512 & 727.2 \\
        WebSSL~\cite{fan2025scaling} & 303.7 & 512$\times$512 & 951.3 \\
        \rowcolor{blue!10}
        SdLIP (ours) & 303.2 & 512$\times$512 & 753.1 \\
        \bottomrule
    \end{tabular}
\end{table}

\begin{table*}[t]
    \centering
    \caption{\textbf{Ablation of decoupled tokens and alignment in pre-training.} All variants share the same backbone, 200M data, and training recipe. Composer: learnable {\sem} tokens, Spatial: spatial alignment, Caption: caption supervision.}
    \label{tab:ablation_components}
    \small
    \resizebox{1.0\linewidth}{!}{
    \setlength{\tabcolsep}{10pt}
    \begin{tabular}{l |cc| cccc}
        \toprule
        & Composer & Spatial & General$\uparrow$ & VSI$\uparrow$ & VOC$\uparrow$ & KITTI $\delta_1$$\uparrow$ \\
        \midrule
        DINOv3 + Caption & & & 52.8 & 51.3 & 46.7 & 66.3 \\
        DINOv3 + Caption + Spatial & & $\checkmark$ & 53.0 & 53.1 & 82.6 & 82.4 \\
        \rowcolor{blue!10}
        SdLIP & $\checkmark$ & $\checkmark$ & \textbf{59.0} & \textbf{61.1} & \textbf{84.5} & \textbf{84.7} \\
        \bottomrule
    \end{tabular}
    }
\end{table*}

\begin{figure*}[t!]
\centering
\includegraphics[width=0.99\linewidth]{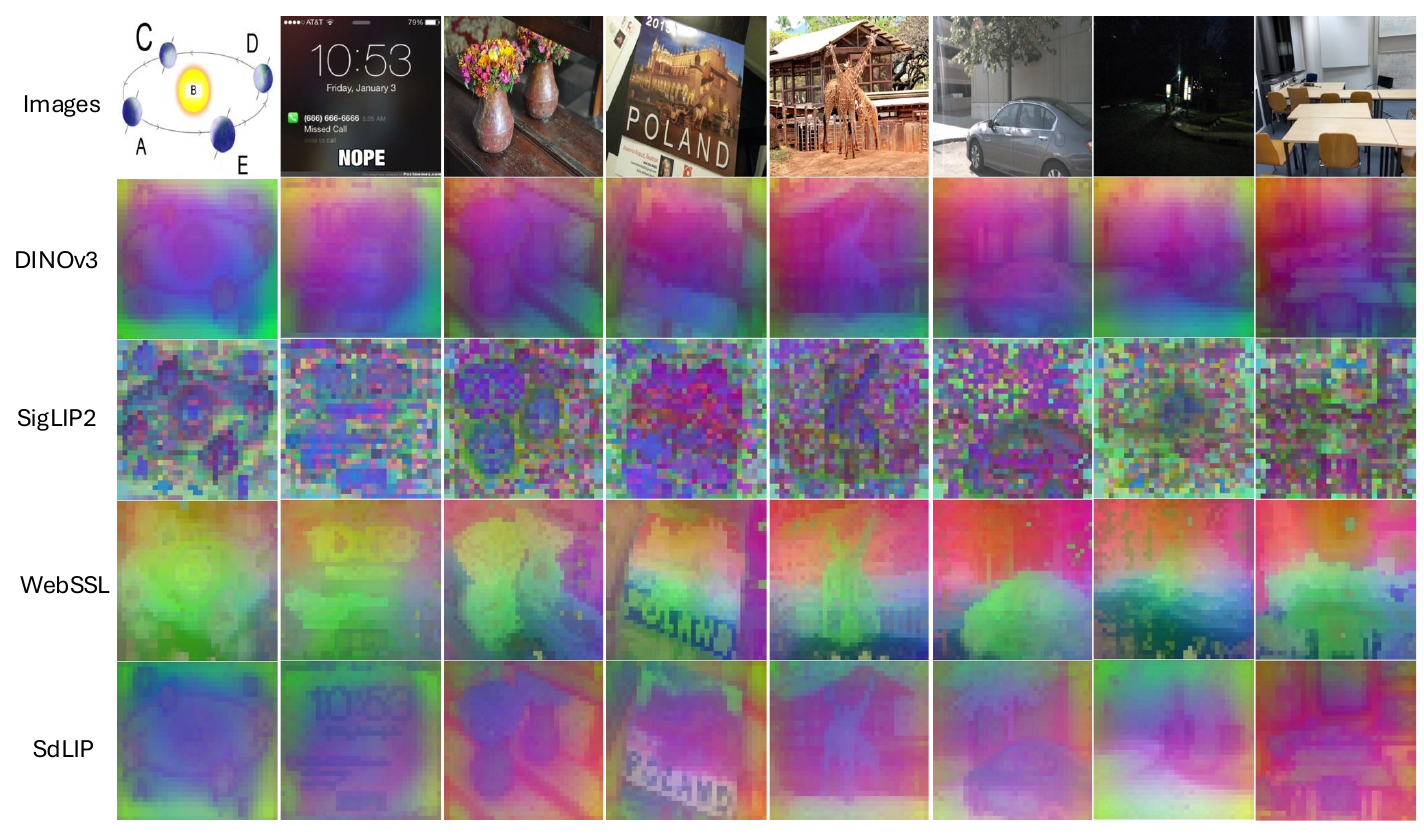}
\caption{
\textbf{PCA visualization of patch-level features.} Spatial-token features of each frozen encoder are projected onto the first three principal components (shown as RGB). DINOv3 cleanly separates objects from the background, illustrating its strong spatial representation. SigLIP2 produces noisy, semantic-dominated features with little spatial structure. WebSSL recovers object layouts with visibly lower fidelity than DINOv3. SdLIP achieves stronger spatial structure while highlighting foreground objects more sharply.
}
\label{fig_pca}
\end{figure*}

\subsection{Ablation Study}
\label{sec:ablation}

We ablate the core components of SdLIP: the decoupled {\sem} tokens and spatial alignment to demonstrate the effectiveness of proposed components. Unless otherwise specified, all variants are pre-trained on the same 30M image--caption pairs with $K{=}32$ {\sem} tokens. We report the average performance over the 18 VQA benchmarks (General), VSI-Bench~\cite{yang2025thinking} (VSI), Pascal VOC~\cite{everingham2010pascal} segmentation, and KITTI~\cite{geiger2012we} depth $\delta_1$, covering both the ``what'' and the ``where'' sides of the representation.

\begin{table}[t]
    \centering
    \caption{\textbf{Ablation of the number of {\sem} tokens $K$.} All variants use the full SdLIP recipe on the same 30M data. $K$ also determines the number of {\sem} tokens.}
    \label{tab:ablation_tokens}
    \small
    \setlength{\tabcolsep}{10pt}
    \begin{tabular}{l cccc}
        \toprule
        $K$ & General$\uparrow$ & VSI$\uparrow$ & VOC$\uparrow$ & KITTI $\delta_1$$\uparrow$ \\
        \midrule
        16 & 54.3 & 60.1 & \textbf{84.7} & \textbf{83.7} \\
        \rowcolor{blue!10}
        32 (default) & \textbf{54.6} & \textbf{60.2} & 84.3 & 83.6 \\
        64 & 54.1 & 60.1 & 84.6 & 82.6 \\
        \bottomrule
    \end{tabular}
\end{table}

\begin{table}[t]
    \centering
    \caption{\textbf{Ablation of pre-training data scale.} All variants use the same SdLIP training and evaluation settings.}
    \label{tab:ablation_data}
    \small
    \setlength{\tabcolsep}{10pt}
    \begin{tabular}{l ccccc}
        \toprule
        Data & Tokens & General$\uparrow$ & VSI$\uparrow$ & VOC$\uparrow$ & KITTI $\delta_1$$\uparrow$ \\
        \midrule
        30M & 11.4B & 54.6 & 60.2 & 84.3 & 83.6 \\
        \rowcolor{blue!10}
        200M & 76.3B & \textbf{59.0} & \textbf{61.1} & \textbf{84.5} & \textbf{84.7} \\
        \bottomrule
    \end{tabular}
\end{table}

\noindent\textbf{Composer tokens and spatial alignment.}
Table~\ref{tab:ablation_components} isolates the two components of our design. The variant without {\sem} tokens routes caption supervision (DINOv3 + Caption + Spatial) directly through the {\spa} tokens, which recovers the entangled single-representation baseline. The variant without spatial alignment (DINOv3 + Caption) keeps the {\spa} tokens but removes the $\ell_1$ spatial alignment to the SSL teacher, validating whether spatial representation survives language supervision without explicit alignment and providing the DINOv3~\cite{simeoni2025dinov3} baseline trained with caption supervision and the same pre-training data. The full model achieves the best results across all four metrics. Removing the {\sem} tokens hurts all metrics, with general VQA dropping from 59.0 to 53.0 and VSI-Bench~\cite{yang2025thinking} from 61.1 to 53.1, confirming that {\sem} tokens are necessary for SdLIP. Moreover, dense prediction also degrades, showing that decoupling benefits both sides rather than trading between them. The vanilla DINOv3~\cite{simeoni2025dinov3} baseline trained with caption supervision exhibits a significant performance drop, due to a degradation in its spatial representation. These results effectively demonstrate the effectiveness of proposed components.

To explore the visual representations learned by different methods, we perform PCA to visualize patch features across a diverse range of conditions, including documents, outdoor and indoor scenes, illustrations, and adverse weather. As shown in Figure~\ref{fig_pca}, SigLIP2~\cite{tschannen2025siglip} produces semantic-dominated features and DINOv3~\cite{simeoni2025dinov3} produces better spatial representation compared to WebSSL~\cite{fan2025scaling}. SdLIP constructs spatial structures more sharply, illustrating its strong semantic and spatial representation capabilities.

\noindent\textbf{Number of {\sem} tokens.}
We vary the number of {\sem} tokens $K \in \{16, 32, 64\}$ to study the {\sem} capacity required by SdLIP. As shown in Table~\ref{tab:ablation_tokens}, increasing $K$ from 16 to 32 yields small gains on General VQA (54.3 to 54.6) and VSI-Bench (60.1 to 60.2). Further increasing $K$ to 64 does not improve General VQA or VSI-Bench and reduces KITTI $\delta_1$ from 83.6 to 82.6. General VQA and VSI-Bench therefore peak at $K{=}32$, whereas dense prediction remains comparatively insensitive to the {\sem} token count. These results indicate that additional semantic capacity beyond 32 tokens brings no obvious benefit, making $K{=}32$ a suitable default for balancing multimodal, spatial, and dense-prediction performance.

\noindent\textbf{Pre-training data scale.}
We study the effect of pre-training data scale by increasing the corpus from 30M image--caption pairs (11.4B tokens) to 200M pairs (76.3B tokens), while keeping the model and downstream training settings fixed. As shown in Table~\ref{tab:ablation_data}, scaling the dataset improves all four evaluation metrics. General VQA shows the largest gain, rising from 54.6 to 59.0, followed by KITTI $\delta_1$, which improves from 83.6 to 84.7. VSI-Bench increases from 60.2 to 61.1, and segmentation improves from 84.3 to 84.5. The stronger gain on General VQA suggests that additional image--caption data primarily enriches language-aligned semantics, while the consistent improvements on VSI-Bench and dense prediction show that this semantic scaling does not compromise spatial representations.

\subsection{The Role of Composer}
To examine how {\sem} contributes to visual representation, we analyze two complementary aspects: gradient interference during pre-training and bidirectional information flow in the trained encoder. The first verifies whether routing caption supervision through {\sem} mitigates interference with spatial alignment, while the second verifies direct information exchange between {\sem} and {\spa} tokens to enhance the visual representation.

\begin{figure*}[t]
    \centering
    \includegraphics[width=0.98\linewidth]{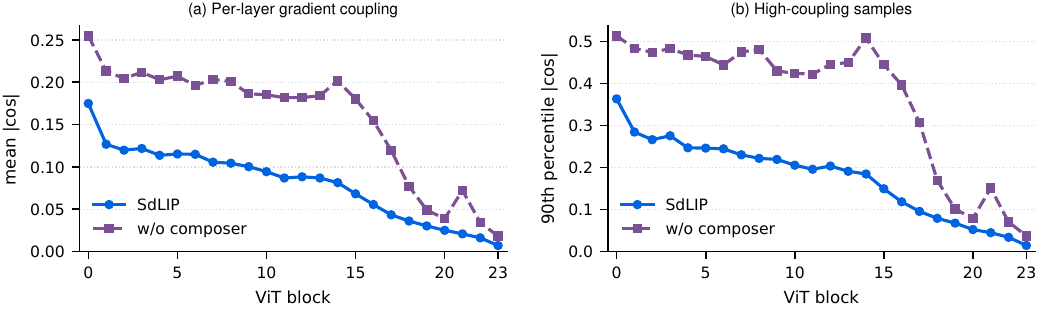}
    \caption{\textbf{Composer decouples semantic and spatial optimization.} Gradient cosines are computed on a shared set of 1,000 pre-training samples at trained vision encoders. (a) Mean absolute gradient cosine by ViT block. (b) The 90th percentile of absolute cosine, highlighting highly coupled cases. Larger absolute values indicate stronger gradient interference.}
    \label{fig:supp_composer_gradient}
\end{figure*}

\begin{figure*}[t]
    \centering
    \includegraphics[width=0.98\linewidth]{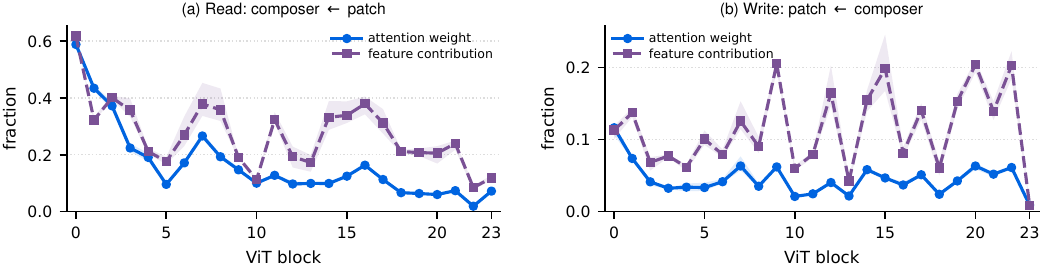}
    \caption{\textbf{Bidirectional interaction between composer and patch tokens.} Results use trained vision encoders and are macro-averages over NYUv2, ADE20K, PASCAL VOC, and KITTI, totaling 3,652 images. Attention updates are decomposed after the output projection using the original forward pass. Read denotes Composer queries attending to patch keys, and write denotes patch queries attending to Composer keys. (a) Per-layer attention weight and feature contribution for composer read. (b) Per-layer attention weight and feature contribution for composer write.}
    \label{fig:supp_composer_forward}
\end{figure*}

\noindent\textbf{Optimization decoupling.}
We first quantify the gradient interference between caption and spatial supervision in trained vision encoders. For each of the 1,000 matched pre-training samples, we separately backpropagate the two objectives and compute their gradient cosine within each ViT~\cite{dosovitskiy2020image} block. We report the mean absolute cosine to measure typical interference strength and its 90th percentile to characterize severe coupling. Larger values indicate stronger coupling between the two optimization directions and consequently a greater potential for caption supervision to interfere with spatial alignment.

The entangled baseline removes {\sem} and applies both objectives directly to {\spa}. As shown in Figure~\ref{fig:supp_composer_gradient}, it maintains a mean absolute cosine of 0.18--0.25 through the first 15 ViT blocks, with a 90th percentile of 0.42--0.51. In contrast, gradient coupling in SdLIP decreases from 0.175 at block 0 to 0.081 at block 14 and 0.007 at the final block. Interference in the entangled baseline therefore persists across shallow and intermediate blocks, whereas it steadily diminishes in SdLIP. This difference supports the intended role of {\sem}: separating the direct targets of caption and spatial supervision reduces interference in the shared vision encoder, rather than reversing an inherently conflicting optimization direction. We further note that caption gradients are approximately 150--2500 times larger than spatial gradients during pre-training. Therefore, {\sem} tokens are not intended to balance the magnitudes of the two loss terms, but rather to fundamentally constrain gradient interference.

\noindent\textbf{Bidirectional interaction.}
We next decompose the original attention computation into {\sem} tokens and {\spa} tokens. For a query token $i$ and a key group $g$, we define
\[
U_g=\sum_h\sum_{j\in g}A_{ij}^{(h)}V_j^{(h)}W_o^{(h)},
\]
where $A_{ij}^{(h)}$ is the attention weight from query $i$ to key $j$ in head $h$, $V_j^{(h)}$ is the corresponding value, and $W_o^{(h)}$ is the output-projection block for head $h$. Thus, $U_g$ is the post-projection attention update contributed by keys in group $g$, while $U_{\mathrm{total}}$ is the full update from all keys. We define the feature contribution of group $g$ as
\[
\frac{\|U_g\|}{\|U_g\|+\|U_{\mathrm{total}}-U_g\|}.
\]
The analysis uses all 24 layers and 3,652 images from NYUv2~\cite{silberman2012indoor}, ADE20K~\cite{zhou2019semantic}, and PASCAL VOC~\cite{everingham2010pascal}, and KITTI~\cite{geiger2012we} validation images. We report macro-averages over the four datasets.

Figure~\ref{fig:supp_composer_forward} (a), (b) shows nonzero attention weights and feature contributions in both directions throughout the encoder. Composer read has an average attention weight of 0.165 and a feature contribution of 0.271, while Composer write has an attention weight of 0.045 and a feature contribution of 0.114. These measurements establish direct bidirectional information exchange at the level of actual attention updates, rather than merely showing that the two token sets share a backbone.

These findings complement the optimization analysis. Composer reduces gradient interference during pre-training and maintains direct bidirectional interaction with {\spa} tokens in the learned vision encoder. This is consistent with the main ablation study: although the dense probes consume only {\spa}, SdLIP outperforms the baseline without composer tokens on VOC (84.5 versus 82.6) and KITTI $\delta_1$ (84.7 versus 82.4). The two analyses together establish both an optimization role and a forward-computation role for Composer.



%% file: contents/4_conclusion.tex
\section{Conclusion}
\label{sec:conclusion}
We presented SdLIP, a vision foundation model that combines strong semantic and spatial capabilities through token-level decoupling. A compact set of {\sem} tokens decouples caption supervision from {\spa} tokens and further organizes {\spa} tokens through shared attention, yielding spatial representations that surpass the SSL teacher. Under identical frozen-encoder protocols, SdLIP matches SigLIP2 on general VQA, surpasses DINOv3 on dense prediction, and achieves stronger spatial intelligence and robotic intelligence. Ablations and PCA visualization show that spatial alignment prevents severe dense-feature degradation, while {\sem} tokens improve both semantic and spatial performance, demonstrating the effectiveness of SdLIP.

\section{Limitations and Future work}
\subsection{Limitations}
Currently, SdLIP is initialized from a pretrained DINOv3 backbone~\cite{simeoni2025dinov3} and further trained on a dataset of 200M image--caption pairs. Although SdLIP produces strong visual representations, it leaves the interaction between the proposed {\sem} tokens and the representation learning objectives during the original SSL pretraining phase unexplored. Moreover, our training scale remains relatively small compared with large-scale language--image pre-training datasets such as SigLIP2, which may limit the data diversity and scaling potential of the current pre-training.

\subsection{Future work}
In the future, we aim to further improve the pre-training scale of SdLIP to produce stronger visual representation with datasets containing billions of image--caption pairs. In addition, we plan to incorporate action data, such as robot trajectories and manipulation demonstrations, into pre-training. We expect SdLIP trained with action data to produce a visual representation that captures not only semantic and spatial structures but also action-relevant understanding and physical interactions, thereby providing a stronger foundation for both multimodal understanding and physical intelligence.

%% file: contents/6_supp.tex
\clearpage
\setcounter{section}{0}
\maketitlesupplementary
This supplementary material provides additional details and results for SdLIP. We first illustrate the details of pre-training and downstream datasets, and then present the downstream model architectures and training details. We subsequently provide additional ablation studies and visualizations to further examine the semantic and spatial representations learned by SdLIP. The table of contents below serves as a guide to the specific sections of interest.

\begingroup
\hypersetup{linkcolor=black}
\startcontents[supplementary]
\printcontents[supplementary]{}{1}{\section*{ Contents}}
\endgroup

\section{Datasets}
\subsection{Pre-training Datasets}

\begin{figure*}[t]
\centering
\includegraphics[width=0.9\linewidth]{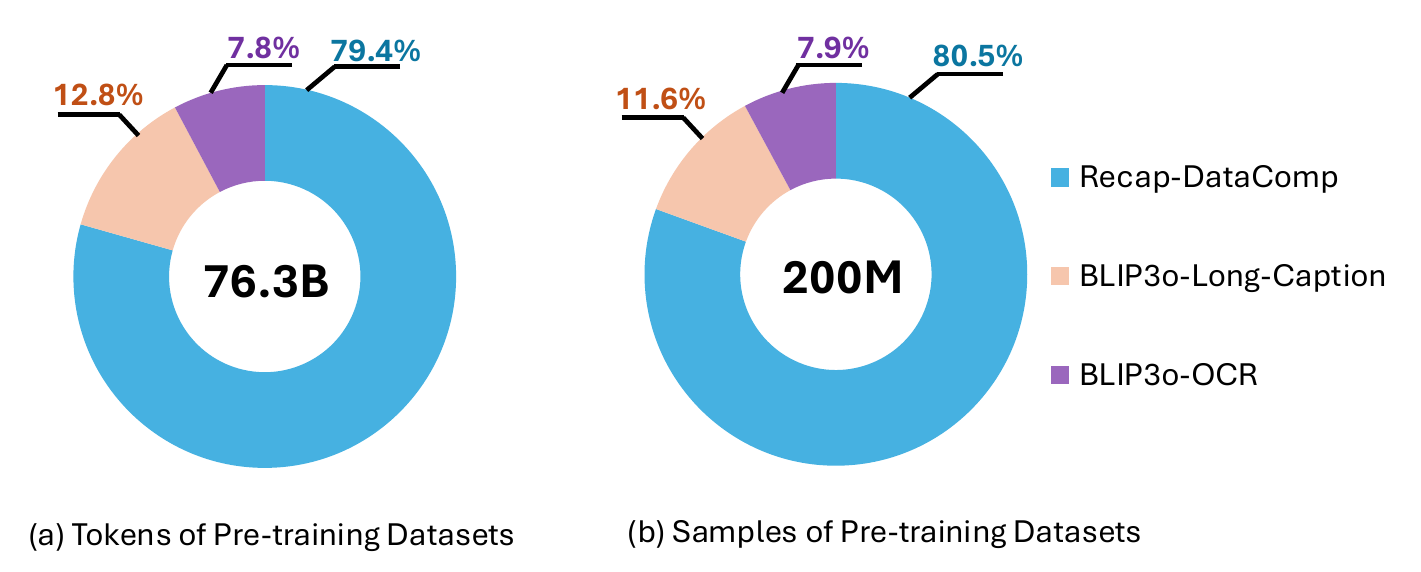}
\caption{
\textbf{Composition of the pre-training dataset.} (a) Token distribution of the pre-training dataset, comprising 76.3B tokens in total. Recap-DataComp, BLIP3o-Long-Caption, and BLIP3o-OCR account for 79.4\%, 12.8\%, and 7.8\% of the data, respectively. (b) Sample distribution of the pre-training dataset, comprising 200M image--caption pairs in total. Recap-DataComp, BLIP3o-Long-Caption, and BLIP3o-OCR account for 80.5\%, 11.6\%, and 7.9\% of the data, respectively.
}
\label{fig_pretrain_data}
\end{figure*}

We construct our pre-training corpus from Recap-DataComp-1B~\cite{gadre2023datacomp,li2024if}, BLIP3o-Long-Caption~\cite{chen2025blip3,chen2025blip3o}, and BLIP3o-OCR~\cite{chen2025blip3,chen2025blip3o}. As shown in Figure~\ref{fig_pretrain_data}, the mixture contains 200M image--caption pairs and 76.3B tokens in total, including image tokens. Recap-DataComp~\cite{gadre2023datacomp,li2024if}, BLIP3o-Long-Caption~\cite{chen2025blip3,chen2025blip3o}, and BLIP3o-OCR~\cite{chen2025blip3,chen2025blip3o} account for 80.5\%, 11.6\%, and 7.9\% of the mixture, respectively. For training tokens, Recap-DataComp~\cite{gadre2023datacomp,li2024if}, BLIP3o-Long-Caption~\cite{chen2025blip3,chen2025blip3o}, and BLIP3o-OCR~\cite{chen2025blip3,chen2025blip3o} account for 79.4\%, 12.8\%, and 7.8\% of the mixture, respectively. This combination provides broad image--text coverage, detailed long-form descriptions, and supervision from text-rich images, supplying complementary language signals for aligning the {\sem} tokens.

\subsection{Downstream Datasets}

We use the same downstream datasets and evaluation protocols for every vision encoder to ensure a controlled comparison of visual representations.

\noindent\textbf{Vision-centric dense prediction.} For semantic segmentation, we train a separate linear head for each dataset on the training splits of ADE20K~\cite{zhou2019semantic} and PASCAL VOC~\cite{everingham2010pascal}, and report mIoU on their respective validation splits. For relative depth estimation, we follow Depth Anything~\cite{yang2024depth,yang2024depthv2} and train a single model on synthetic data from Hypersim~\cite{roberts2021hypersim}, TartanAir~\cite{wang2020tartanair}, SMD~\cite{tosi2021smd}, and Virtual KITTI~\cite{cabon2020virtual}. The same model is then evaluated in a zero-shot setting on two real-world benchmarks, KITTI~\cite{geiger2012we} and NYUv2~\cite{silberman2012indoor}, using AbsRel and $\delta_1$ as evaluation metrics.

\noindent\textbf{Multimodal understanding.} We evaluate 18 VQA benchmarks in four categories: General, Knowledge, OCR \& Chart, and Vision-Centric. Table~\ref{tab:vqa_benchmarks} summarizes the multimodal benchmarks, their categories, and the number of evaluation questions.

\begin{table}[t]
    \centering
    \caption{\textbf{Multimodal evaluation benchmarks.} The 18 VQA benchmarks used in our evaluation, grouped into four categories. Counts: the number of questions correspond to the evaluation splits used in our experiments.}
    \label{tab:vqa_benchmarks}
    \footnotesize
    \setlength{\tabcolsep}{5pt}
    \begin{tabular}{llr}
        \toprule
        Benchmark & Category & Counts \\
        \midrule
        MME-P~\cite{fu2026mme} & General & 2,114 \\
        SEED~\cite{ge2023planting} & General & 14,233 \\
        MMBench-EN~\cite{liu2024mmbench} & General & 4,377 \\
        GQA~\cite{hudson2019gqa} & General & 12,578 \\
        POPE~\cite{li2023evaluating} & General & 9,000 \\
        MMStar~\cite{chen2024we} & General & 1,500 \\
        \midrule
        MMMU~\cite{yue2024mmmu} & Knowledge & 900 \\
        MathVista~\cite{lu2024mathvista} & Knowledge & 1,000 \\
        AI2D~\cite{hiippala2021ai2d} & Knowledge & 3,088 \\
        SQA~\cite{lu2022learn} & Knowledge & 2,017 \\
        \midrule
        ChartQA~\cite{masry2022chartqa} & OCR \& Chart & 2,500 \\
        TextVQA~\cite{singh2019towards} & OCR \& Chart & 5,000 \\
        OCRBench~\cite{liu2024ocrbench} & OCR \& Chart & 1,000 \\
        DocVQA~\cite{mathew2021docvqa} & OCR \& Chart & 5,188 \\
        \midrule
        MMVP~\cite{tong2024eyes} & Vision-Centric & 300 \\
        RealWorldQA~\cite{realworldqa2024} & Vision-Centric & 765 \\
        CV-Bench 2D~\cite{tong2024cambrian} & Vision-Centric & 1,438 \\
        CV-Bench 3D~\cite{tong2024cambrian} & Vision-Centric & 1,200 \\
        \bottomrule
    \end{tabular}
\end{table}

\noindent\textbf{Spatial intelligence.} We evaluate eight benchmarks covering spatial perception and reasoning. Table~\ref{tab:spatial_benchmarks} summarizes the spatial benchmarks, their input formats, and the number of evaluation questions. The same benchmarks are used for both the controlled comparison across vision encoders and the comparison with existing general and spatial-specialized MLLMs.

\begin{table}[t]
    \centering
    \caption{\textbf{Spatial-intelligence evaluation benchmarks.} The eight benchmarks used in our evaluation, grouped by visual input format. Image (Mixed) includes both single- and multi-image, while Image + Video also includes video. Counts: the number of questions correspond to the evaluation splits used in our experiments. By default, we sample 32 frames from a single video.}
    \label{tab:spatial_benchmarks}
    \footnotesize
    \setlength{\tabcolsep}{5pt}
    \begin{tabular}{llr}
        \toprule
        Benchmark & Category & Counts \\
        \midrule
        VSI-Bench~\cite{yang2025thinking} & Video (32 frames) & 5,131 \\
        \midrule
        3DSRBench~\cite{ma20253dsrbench} & Single-Image & 5,157 \\
        EmbSpatial~\cite{du2024embspatial} & Single-Image & 3,640 \\
        ViewSpatial~\cite{li2026viewspatial} & Single-Image & 5,712 \\
        \midrule
        MMSI-Bench~\cite{yang2026mmsi} & Multi-Image & 1,000 \\
        MindCube~\cite{yin2025spatial} & Multi-Image & 1,050 \\
        \midrule
        BLINK~\cite{fu2024blink} & Image (Mixed) & 1,901 \\
        SITE~\cite{wang2025site} & Image + Video (32 frames) & 8,068 \\
        \bottomrule
    \end{tabular}
\end{table}

\noindent\textbf{Robotic intelligence.} We evaluate robotic intelligence on LIBERO~\cite{liu2023libero} and CALVIN~\cite{mees2022calvin}. LIBERO reports the average success rate over the Spatial, Object, Goal, and Long suites, while CALVIN reports the average number of consecutively completed tasks in long-horizon evaluation.

\section{Architecture Details}

\begin{figure*}[t]
\centering
\includegraphics[width=0.99\linewidth]{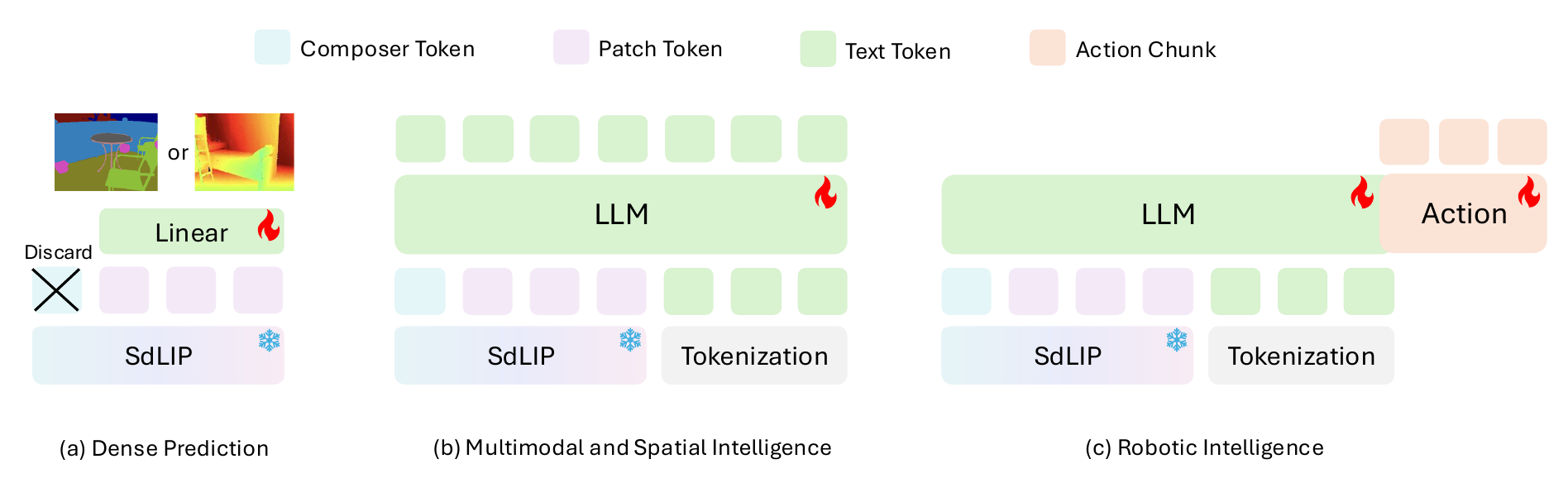}
\caption{
\textbf{Downstream architecture details.} Snowflakes and flames denote frozen and trainable components, respectively. (a) For dense prediction, the {\sem} tokens are discarded and a trainable linear head is applied to the {\spa} tokens for semantic segmentation or relative depth estimation. (b) For multimodal and spatial intelligence, the {\sem} and {\spa} tokens are concatenated together with tokenized text to a trainable LLM and spatial intelligence models use the same architecture followed by spatial supervised fine-tuning. (c) For robotic intelligence, the MLLM is coupled with a trainable flow-based action expert to predict action chunks. The SdLIP encoder remains frozen in all downstream evaluation settings.
}
\label{fig_downstream_details}
\end{figure*}

Figure~\ref{fig_downstream_details} summarizes the downstream adaptation of SdLIP. Other vision encoders adopt the same architecture without composer token. The vision encoder is kept frozen in every setting, and only task-specific components are optimized. This protocol isolates the quality of the pre-trained visual representation from per-task fine-tuning of the backbone.

\subsection{Vision-centric Dense Prediction}

For semantic segmentation and relative depth estimation, SdLIP produces {\sem} and {\spa} tokens after feature encoding. Then, we discard the {\sem} tokens and attach a trainable linear head to the full set of {\spa} tokens, following the standard DINOv3 evaluation protocol. The linear head is the only optimized component, while the SdLIP encoder remains frozen. This setting directly probes whether the visual representations produced by different vision encoders preserve the local spatial structure required by dense prediction tasks.

\subsection{Multimodal and Spatial Intelligence}

For multimodal and spatial intelligence, we concatenate the {\sem} and {\spa} tokens, project them into the language embedding space, and feed them together with text tokens by a projector to a Qwen3-8B LLM~\cite{yang2025qwen3}, following the Cambrian-1  training recipe~\cite{tong2024cambrian}. The {\sem} tokens provide compact language-aligned semantics, while the {\spa} tokens retain fine-grained visual details. Moreover, for spatial intelligence, we start from the same MLLM and perform supervised fine-tuning on spatial fine-tuning data~\cite{cai2026scaling}, without changing the vision architecture or unfreezing the SdLIP encoder.

\subsection{Robotic Intelligence}

For robotic intelligence, the trained MLLM serves as the vision--language--action backbone. We attach a flow-matching action expert~\cite{intelligence2025pi05} that generates action chunks conditioned on the visual observations and language instructions. The SdLIP encoder remains frozen throughout VLA training, while the LLM and action expert are trainable. Therefore, differences in manipulation performance can be attributed to the frozen visual representation rather than to different vision-encoder fine-tuning strategies.

\section{Training Details}

\subsection{Pre-training}

We initialize the vision backbone from DINOv3-L/16~\cite{simeoni2025dinov3} and optimize it at $256{\times}256$ resolution, yielding 256 {\spa} tokens with a patch size of $16{\times}16$. The 32 learnable {\sem} tokens are initialized from the class-token embedding and share the same vision backbone with the {\spa} tokens. A frozen Qwen3-0.6B~\cite{yang2025qwen3} serves as the caption head, while a frozen DINOv3-L/16 backbone provides the spatial targets. We train the vision backbone, {\sem} tokens, and both two-layer MLP projectors, but freeze the class and register tokens. The caption loss is routed exclusively through the {\sem} tokens, and the spatial loss applies an $\ell_1$ objective to {\spa} tokens after the interaction with {\sem} tokens. The total objective is $\mathcal{L}=\mathcal{L}_{\mathrm{cap}}+\mathcal{L}_{\mathrm{spa}}$.

We pre-train SdLIP for 24,414 optimization steps with 200M pre-training dataset. Moreover, we use learning rate of $1{\times}10^{-3}$ for training projectors and composer tokens, and use $1{\times}10^{-4}$ for training the vision encoder. The global batch size is  set to 8,192. Table~\ref{tab:pretrain_details} summarizes the full pre-training configuration.

\begin{table}[t]
    \centering
    \caption{\textbf{Pre-training details.} The detailed optimization configuration for SdLIP pre-training.}
    \label{tab:pretrain_details}
    \footnotesize
    \setlength{\tabcolsep}{5pt}
    \begin{tabular}{ll}
        \toprule
        Config & Value \\
        \midrule
        Data & 200M image--caption pairs \\
        Iterations & 24,414 \\
        Global batch size & 8,192 \\
        Input resolution & $256{\times}256$ \\
        Patch size & $16{\times}16$ \\
        {\spa} / {\sem} tokens & 256 / 32 \\
        Precision & BF16 \\
        Optimizer & AdamW \\
        Projector learning rate & $1{\times}10^{-3}$ \\
        Composer learning rate & $1{\times}10^{-3}$ \\
        Backbone learning rate & $1{\times}10^{-4}$ \\
        Learning rate schedule & Cosine decay \\
        Warmup ratio & 0.01 \\
        Weight decay & 0.0 \\
        Optimizer momentum & $\beta_1,\beta_2=0.9,0.999$ \\
        Optimizer epsilon & $1{\times}10^{-8}$ \\
        Maximum gradient norm & 1.0 \\
        Seed & 42 \\
        Caption / spatial loss weights & 1.0 / 1.0 \\
        \bottomrule
    \end{tabular}
\end{table}

\subsection{Downstream Training}

\noindent\textbf{Vision-centric dense prediction.}
For both segmentation and relative depth estimation, we discard the {\sem} tokens after the feature encoding. The entire vision encoder is frozen and only the linear head is optimized. The segmentation head is a single $1{\times}1$ convolution mapping each patch feature to 150 classes for ADE20K~\cite{zhou2019semantic} or 21 classes for PASCAL VOC~\cite{everingham2010pascal}. The depth head instead uses a single $1{\times}1$ convolution to predict log-depth.

All linear heads are optimized with AdamW using a learning rate of $2{\times}10^{-4}$. with weight decay of 0.01. Segmentation uses cross-entropy loss. Depth estimation uses $\mathcal{L}=\mathcal{L}_{\mathrm{ssi}}+0.5\mathcal{L}_{\mathrm{gm}}$, where $\mathcal{L}_{\mathrm{ssi}}$ is the scale-and-shift-invariant loss and $\mathcal{L}_{\mathrm{gm}}$ is the gradient-matching loss, both computed in log-depth space. Table~\ref{tab:dense_training_details} summarizes the task-specific settings.

\begin{table}[t]
    \centering
    \caption{\textbf{Dense-prediction training details.} All tasks use frozen vision encoders and optimize only the linear heads.}
    \label{tab:dense_training_details}
    \footnotesize
    \setlength{\tabcolsep}{3pt}
    \begin{tabular}{lccc}
        \toprule
        Config & ADE20K & PASCAL VOC & Relative Depth \\
        \midrule
        Training images & 20,210 & 10,582 & 408,483 \\
        Epochs & 60 & 60 & 20 \\
        Batch size & 32 & 64 & 128 \\
        Resolution & $512{\times}512$ & $512{\times}512$ & $512{\times}512$ \\
        Base learning rate & $5{\times}10^{-6}$ & $5{\times}10^{-6}$ & $5{\times}10^{-6}$ \\
        Head learning rate & $2{\times}10^{-4}$ & $2{\times}10^{-4}$ & $2{\times}10^{-4}$ \\
        Weight decay & 0.01 & 0.01 & 0.01 \\
        \bottomrule
    \end{tabular}
\end{table}

\noindent\textbf{Multimodal intelligence.}
Following the Cambrian-1 recipe~\cite{tong2024cambrian}, general multimodal post-training consists of projector alignment and instruction tuning. The alignment stage uses 2M Cambrian~\cite{tong2024cambrian} alignment samples for one epoch and optimizes only the two-layer MLP projector, with both Qwen3-8B~\cite{yang2025qwen3} LLM and the vision encoder frozen. The instruction-tuning stage uses Cambrian-7M~\cite{tong2024cambrian} samples and optimizes Qwen3-8B~\cite{yang2025qwen3} LLM and the projector while keeping the vision encoder frozen. Images are resized to $256{\times}256$ throughout training.

We train MLLM with different vision encoders for 110,439 steps with a global batch size of 64. Qwen3-8B~\cite{yang2025qwen3} LLM and the projector use the same learning rate of $2{\times}10^{-5}$. As shown in Table~\ref{tab:multimodal_training_details}, we report the detailed training configuration.

\begin{table}[t]
    \centering
    \caption{\textbf{Multimodal training details.} The alignment stage trains only the projector. The instruction-tuning stage trains Qwen3-8B LLM and the projector with the vision encoder frozen.}
    \label{tab:multimodal_training_details}
    \footnotesize
    \setlength{\tabcolsep}{5pt}
    \begin{tabular}{ll}
        \toprule
        Config & Value \\
        \midrule
        Alignment data & 2,513,164 samples \\
        Instruction-tuning data & 7,068,079 samples \\
        Instruction-tuning iterations & 110,439 \\
        Global batch size & 64 \\
        LLM / projector learning rate & $2{\times}10^{-5}$ \\
        Optimizer & AdamW \\
        Learning rate schedule & Cosine decay \\
        Warmup ratio & 0.01 \\
        Weight decay & 0.0 \\
        Maximum gradient norm & 1.0 \\
        Model maximum length & 16,384 \\
        Precision & BF16 \\
        \bottomrule
    \end{tabular}
\end{table}

\noindent\textbf{Spatial intelligence.}
We report the training details of the controlled comparison and large-scale experiment in Table~\ref{tab:spatial_training_details}. For the controlled comparison across vision encoders, we randomly sample 800,000 examples from SenseNova-SI-8M~\cite{cai2026scaling} and perform supervised fine-tuning based on the trained multimodal model. The LLM and projector are trainable, while the vision encoder remains frozen. This setting uses a global batch size of 64 and runs for 12,500 steps. For the larger-scale experiment, we use all 8M samples with a global batch size of 128. Both settings initialize from the same general multimodal model and use a learning rate of $2{\times}10^{-5}$.

\begin{table}[t]
    \centering
    \caption{\textbf{Spatial intelligence training details.} The controlled experiment and large-scale experiment use 800K and 8M spatial tuning data, respectively.}
    \label{tab:spatial_training_details}
    \footnotesize
    \setlength{\tabcolsep}{4pt}
    \renewcommand{\arraystretch}{1.05}
    \begin{tabular}{lcc}
        \toprule
        Config & Controlled & Larger-scale \\
        \midrule
        Training samples & 800,000 & 8,164,067 \\
        Iterations & 12,500 & 63,782 \\
        Global batch size & 64 & 128 \\
        Learning rate & $2{\times}10^{-5}$ & $2{\times}10^{-5}$ \\
        Optimizer & \multicolumn{2}{c}{AdamW} \\
        Learning rate schedule & \multicolumn{2}{c}{Cosine decay, warmup ratio 0.01} \\
        Weight decay & \multicolumn{2}{c}{0.0} \\
        Model maximum length & \multicolumn{2}{c}{16,384} \\
        Precision & \multicolumn{2}{c}{BF16} \\
        \bottomrule
    \end{tabular}
\end{table}

\noindent\textbf{Robotic intelligence.}
For both LIBERO~\cite{liu2023libero} and CALVIN~\cite{mees2022calvin}, we initialize VLA models from trained multimodal models and a pretrained $\pi_{0.5}$ Gemma-300M action expert~\cite{intelligence2025pi05}. The vision encoder is frozen throughout training. We additionally introduce a projector to feed output tokens of Qwen3-8B~\cite{yang2025qwen3} LLM to the action expert. VLA models receive RGB images of different cameras, each preprocessed to $256{\times}256$, without proprioceptive state tokens. We use the flow-matching~\cite{lipman2022flow} velocity loss to train 10-step action chunks. For LIBERO~\cite{liu2023libero}, we train VLA models for all four suites. For CALVIN~\cite{mees2022calvin}, we use scenes A, B, and C for training and scene D for zero-shot evaluation.


\begin{table}[t]
    \centering
    \caption{\textbf{VLA training details.} We use the same training recipe for LIBERO and CALVIN.}
    \label{tab:vla_training_details}
    \footnotesize
    \setlength{\tabcolsep}{5pt}
    \begin{tabular}{ll}
        \toprule
        Config & Value \\
        \midrule
        Optimizer steps & 30,000 \\
        Global batch size & 128 \\
        Action chunk length & 10 \\
        Learning rate & $5{\times}10^{-5}$ \\
        Optimizer & AdamW \\
        Weight decay & $1{\times}10^{-10}$ \\
        Warmup & 10,000 steps \\
        Maximum gradient norm & 1.0 \\
        EMA decay & 0.999 \\
        Precision & mixed (FP32 and BF16) \\
        \bottomrule
    \end{tabular}
\end{table}

\begin{table*}[t]
    \centering
    \caption{\textbf{Detailed results on VSI-Bench.} The first four tasks use MRA score, and the last four use Accuracy score.}
    \label{tab:supp_vsi_details}
    \small
    \resizebox{1.0\linewidth}{!}{
    \setlength{\tabcolsep}{5pt}
    \begin{tabular}{lccccccccc}
        \toprule
        \multirow{2}{*}{Method} & \multirow{2}{*}{Avg.} & \multicolumn{4}{c}{Numerical Answer} & \multicolumn{4}{c}{Multiple-Choice Answer} \\
        \cmidrule(lr){3-6} \cmidrule(lr){7-10}
        & & Obj. Count & Abs. Dist. & Obj. Size & Room Size & Rel. Dist. & Rel. Dir. & Route Plan & Appear. Order \\
        \midrule
        SigLIP2~\cite{tschannen2025siglip} & 51.2 & 67.2 & 32.2 & 68.3 & 55.1 & 45.1 & 47.4 & 39.7 & 54.7 \\
        DINOv3~\cite{simeoni2025dinov3} & 54.9 & 52.2 & 42.0 & 69.3 & 60.1 & 56.2 & 53.8 & 36.6 & 68.8 \\
        WebSSL~\cite{fan2025scaling} & 53.7 & 67.9 & 38.2 & 68.4 & 57.6 & 49.0 & 48.1 & 38.7 & 61.8 \\
        \rowcolor{blue!10} SdLIP (ours) & \textbf{61.1} & \textbf{71.1} & \textbf{47.7} & \textbf{71.7} & \textbf{60.6} & \textbf{62.0} & \textbf{64.2} & \textbf{40.2} & \textbf{71.5} \\
        \bottomrule
    \end{tabular}
    }
\end{table*}

\begin{table*}[t!]
    \centering
    \caption{\textbf{Detailed results on 3DSRBench.} All scores are vanilla multiple-choice accuracy.}
    \label{tab:supp_3dsr_details}
    \small
    \resizebox{1.0\linewidth}{!}{
    \setlength{\tabcolsep}{4pt}
    \begin{tabular}{lccccccccccccc}
        \toprule
        \multirow{2}{*}{Method} & \multirow{2}{*}{Avg.} & Height & \multicolumn{3}{c}{Location} & \multicolumn{5}{c}{Multi-Object} & \multicolumn{3}{c}{Orientation} \\
        \cmidrule(lr){3-3} \cmidrule(lr){4-6} \cmidrule(lr){7-11} \cmidrule(lr){12-14}
        & & Higher & Above & Closer & Next To & Closer & Facing & Parall. & Same Dir. & Viewpoint & Front & Left & Viewpoint \\
        \midrule
        SigLIP2~\cite{tschannen2025siglip} & 47.0 & 51.1 & \textbf{51.1} & 73.2 & 45.7 & 63.7 & 64.0 & 45.7 & 49.0 & 23.4 & 47.7 & 34.5 & 25.9 \\
        DINOv3~\cite{simeoni2025dinov3} & 49.0 & 51.3 & 45.5 & 77.6 & 49.4 & \textbf{75.3} & 67.1 & 46.6 & 48.8 & 24.0 & 49.0 & 39.7 & 30.5 \\
        WebSSL~\cite{fan2025scaling} & 48.4 & 51.3 & 48.7 & 73.8 & \textbf{53.2} & 65.6 & 66.3 & 46.5 & 50.3 & 25.9 & 51.2 & 33.8 & 28.5 \\
        \rowcolor{blue!10} SdLIP (ours) & \textbf{52.4} & \textbf{52.8} & 49.3 & \textbf{78.0} & 50.9 & 72.3 & \textbf{72.1} & \textbf{47.9} & \textbf{54.8} & \textbf{28.6} & \textbf{53.3} & \textbf{58.3} & \textbf{32.1} \\
        \bottomrule
    \end{tabular}
    }
\end{table*}

\begin{table}[t!]
    \centering
    \caption{\textbf{Detailed results on EmbSpatial-Bench.} All scores are multiple-choice accuracy.}
    \label{tab:supp_embspatial_details}
    \small
    \setlength{\tabcolsep}{5pt}
    \begin{tabular}{lcccc}
        \toprule
        Method & Overall & MP3D & AI2-THOR & ScanNet \\
        \midrule
        SigLIP2~\cite{tschannen2025siglip} & 67.2 & 64.5 & 66.7 & 70.5 \\
        DINOv3~\cite{simeoni2025dinov3} & 65.9 & 61.8 & 66.3 & 69.8 \\
        WebSSL~\cite{fan2025scaling} & 67.4 & 64.3 & 67.2 & 70.7 \\
        \rowcolor{blue!10} SdLIP (ours) & \textbf{73.6} & \textbf{70.2} & \textbf{73.7} & \textbf{77.0} \\
        \bottomrule
    \end{tabular}
\end{table}

\begin{table}[t!]
    \centering
    \caption{\textbf{Detailed results on MindCube-Tiny.} All scores are multiple-choice accuracy.}
    \label{tab:supp_mindcube_details}
    \small
    \setlength{\tabcolsep}{5pt}
    \begin{tabular}{lcccc}
        \toprule
        Method & Overall & Rotation & Among & Around \\
        \midrule
        SigLIP2~\cite{tschannen2025siglip} & 52.0 & 43.0 & 52.3 & 58.8 \\
        DINOv3~\cite{simeoni2025dinov3} & 65.4 & 51.0 & 65.2 & \textbf{77.6} \\
        WebSSL~\cite{fan2025scaling} & 52.4 & 41.5 & 54.5 & 56.0 \\
        \rowcolor{blue!10} SdLIP (ours) & \textbf{67.3} & \textbf{62.5} & \textbf{66.2} & 74.0 \\
        \bottomrule
    \end{tabular}
\end{table}

\begin{table*}[htbp]
    \centering
    \caption{\textbf{Detailed results on MMSI-Bench.} All scores are multiple-choice accuracy. C, O, and R denote camera, object, and reference, respectively. Meas. denotes measurement and MSR denotes multi-step reasoning.}
    \label{tab:supp_mmsi_details}
    \small
    \resizebox{1.0\linewidth}{!}{
    \setlength{\tabcolsep}{10pt}
    \begin{tabular}{lcccccccccccc}
        \toprule
        \multirow{2}{*}{Method} & \multirow{2}{*}{Avg.} & \multicolumn{6}{c}{Positional Relationship} & \multicolumn{2}{c}{Attribute} & \multicolumn{2}{c}{Motion} & MSR \\
        \cmidrule(lr){3-8} \cmidrule(lr){9-10} \cmidrule(lr){11-12} \cmidrule(lr){13-13}
        & & C--C & O--O & R--R & C--O & O--R & C--R & Meas. & Appr. & Cam. & Obj. & --\\
        \midrule
        SigLIP2~\cite{tschannen2025siglip} & 35.0 & 40.9 & 42.6 & 30.9 & 60.5 & \textbf{31.8} & 49.4 & 29.7 & 31.8 & 24.3 & 32.9 & \textbf{22.2} \\
        DINOv3~\cite{simeoni2025dinov3} & 34.8 & \textbf{47.3} & 39.4 & 25.9 & \textbf{72.1} & 25.9 & 56.6 & 31.2 & 27.3 & \textbf{32.4} & 26.3 & 16.7 \\
        WebSSL~\cite{fan2025scaling} & 35.7 & 45.2 & 40.4 & 35.8 & 57.0 & 29.4 & 48.2 & \textbf{37.5} & \textbf{36.4} & 29.7 & 31.6 & 20.2 \\
        \rowcolor{blue!10} SdLIP (ours) & \textbf{38.6} & 45.2 & \textbf{43.6} & \textbf{39.5} & 67.4 & 30.6 & \textbf{63.9} & \textbf{37.5} & 25.8 & 27.0 & \textbf{39.5} & 21.7 \\
        \bottomrule
    \end{tabular}
    }
\end{table*}

\section{Evaluation Details}
We provide a detailed description of the evaluations for the four tasks. For semantic segmentation, we evaluate 2,000 images on ADE20K~\cite{zhou2019semantic} validation set and 1,449 images on PASCAL VOC~\cite{everingham2010pascal} validation set using single-scale inference without test-time augmentation. Each image is directly resized to $512{\times}512$ with bilinear interpolation, and the predicted logits are resized back to the original image resolution before computing mIoU. For relative depth estimation, we use a zero-shot evaluation on real-world datasets and no test-time augmentation. Input images are resized to a short side of 512 pixels while preserving their aspect ratios up to patch-size rounding, resulting in inputs of $512{\times}688$ on NYUv2~\cite{silberman2012indoor} and $512{\times}1696$ on KITTI~\cite{geiger2012we} for patch-16 encoders. Predictions are resized to the original ground-truth resolution before applying the evaluation crop and valid-depth mask. We fit an unconstrained scale and shift for each image in log-depth space, and then compute AbsRel and $\delta_1$ with the standard 1.25 threshold.
For multimodal intelligence, we evaluate all general multimodal benchmarks at $256{\times}256$ image resolution. 
For spatial intelligence, we uniformly sample 32 frames per video and resize all inputs to $256{\times}256$. For robotic intelligence, we evaluate VLA models with 10 Euler denoising steps. On the LIBERO~\cite{liu2023libero} benchmark, we evaluate VLA models with each suite over 500 episodes, obtained from 10 tasks with 50 fixed initial states per task. The maximum horizons for Spatial, Object, Goal, and Long are 220, 280, 300, and 520 environment steps, respectively. On the CALVIN~\cite{mees2022calvin} benchmark, we evaluate zero-shot transfer from scenes A, B, and C to scene D using 1,000 chains, each containing five language-conditioned tasks with a total horizon of 480 steps per chain. We report the average number of consecutively completed tasks (Avg. Len) and the success rates for completing at least $i$ tasks, where $i=1,\ldots,5$.

\begin{table}[t]
    \centering
    \caption{\textbf{Detailed results on SITE.} All scores are chance-adjusted accuracy (CAA), computed after pooling image and video questions. Count, Loc, 3D Inf, MultiV, Rel, and Mov denote counting, localization, 3D information, multi-view reasoning, spatial relations, and movement, respectively.}
    \label{tab:supp_site_details}
    \small
    \setlength{\tabcolsep}{15pt}
    \begin{tabular}{lccccccc}
        \toprule
        Method & Overall & Count & Loc & 3D Inf & MultiV & Rel & Mov \\
        \midrule
        SigLIP2~\cite{tschannen2025siglip} & 23.0 & 34.7 & 33.7 & 9.9 & 4.7 & 33.0 & 17.2 \\
        DINOv3~\cite{simeoni2025dinov3} & 22.2 & 32.0 & 36.7 & 14.0 & -0.2 & 33.2 & 17.2 \\
        WebSSL~\cite{fan2025scaling} & 24.7 & 32.7 & 35.4 & 16.4 & 4.5 & 35.8 & \textbf{22.3} \\
        \rowcolor{blue!10} SdLIP (ours) & \textbf{28.9} & \textbf{40.1} & \textbf{41.0} & \textbf{26.1} & \textbf{6.7} & \textbf{39.0} & 20.6 \\
        \bottomrule
    \end{tabular}
\end{table}

\begin{table*}[t]
    \centering
    \caption{\textbf{Detailed results on ViewSpatial-Bench.} All scores are multiple-choice accuracy. Rel. Dir., Obj. Ori., and Sce. Sim. denote relative direction, object orientation, and scene simulation, respectively.}
    \label{tab:supp_viewspatial_details}
    \small
    \setlength{\tabcolsep}{6pt}
    \begin{tabular}{lcccccc}
        \toprule
        \multirow{2}{*}{Method} & \multirow{2}{*}{Overall} & \multicolumn{2}{c}{Camera-based Tasks} & \multicolumn{3}{c}{Person-based Tasks} \\
        \cmidrule(lr){3-4} \cmidrule(lr){5-7}
        & & Rel. Dir. & Obj. Ori. & Obj. Ori. & Rel. Dir. & Sce. Sim. \\
        \midrule
        SigLIP2~\cite{tschannen2025siglip} & 46.6 & 63.2 & 19.9 & 50.4 & 33.7 & 50.3 \\
        DINOv3~\cite{simeoni2025dinov3} & 52.5 & \textbf{70.3} & 14.5 & \textbf{68.5} & 37.2 & 55.5 \\
        WebSSL~\cite{fan2025scaling} & 48.1 & 66.8 & \textbf{25.7} & 39.2 & 36.7 & 54.8 \\
        \rowcolor{blue!10} SdLIP (ours) & \textbf{54.0} & 69.8 & 23.6 & 51.9 & \textbf{45.1} & \textbf{64.9} \\
        \bottomrule
    \end{tabular}
\end{table*}

\begin{table*}[t]
    \centering
    \caption{\textbf{Detailed results on BLINK.} All scores are multiple-choice accuracy. FuncCr, MV-R, ObjLoc, Refl., SemCr, SpatR, VisCr, and VisSm denote functional correspondence, multi-view reasoning, object localization, reflectance, semantic correspondence, spatial relation, visual correspondence, and visual similarity, respectively.}
    \label{tab:supp_blink_details}
    \small
    \resizebox{1.0\linewidth}{!}{
    \setlength{\tabcolsep}{3pt}
    \begin{tabular}{lccccccccccccccc}
        \toprule
        Method & Avg. & Art & Count & Forensic & FuncCr & IQ & Jigsaw & MV-R & ObjLoc & Depth & Refl. & SemCr & SpatR & VisCr & VisSm \\
        \midrule
        SigLIP2~\cite{tschannen2025siglip} & 43.5 & 44.4 & 55.0 & 16.7 & 30.0 & 25.3 & 54.0 & 48.1 & 45.1 & 75.8 & 31.3 & \textbf{33.1} & 70.6 & 36.6 & 46.7 \\
        DINOv3~\cite{simeoni2025dinov3} & 44.2 & 62.4 & 55.8 & \textbf{25.8} & 27.7 & 27.3 & \textbf{57.3} & 16.5 & \textbf{56.6} & 67.7 & 30.6 & 24.5 & 72.0 & 30.2 & 73.3 \\
        WebSSL~\cite{fan2025scaling} & 43.7 & \textbf{64.1} & 56.7 & 23.5 & 27.7 & \textbf{31.3} & 55.3 & 37.6 & 53.3 & 51.6 & 29.1 & 26.6 & \textbf{76.2} & 28.5 & 57.0 \\
        \rowcolor{blue!10} SdLIP (ours) & \textbf{53.0} & 60.7 & \textbf{59.2} & 25.0 & \textbf{31.5} & 22.7 & 54.7 & \textbf{85.0} & 54.9 & \textbf{81.5} & \textbf{40.3} & 28.1 & 75.5 & \textbf{52.3} & \textbf{76.3} \\
        \bottomrule
    \end{tabular}
    }
\end{table*}

\section{More Experiments}

\subsection{Detailed Results}

We provide detailed per-task results for the controlled spatial-intelligence comparison in Tables~\ref{tab:supp_vsi_details}--\ref{tab:supp_site_details}. All models share the same MLLM training recipe and 800K spatial fine-tuning data. SdLIP achieves the highest overall score on all eight benchmarks, and the category-level results further reveal which aspects of spatial perception and reasoning benefit most from the visual representation of SdLIP.

\noindent\textbf{VSI-Bench, 3DSRBench, and EmbSpatial.} As shown in Table~\ref{tab:supp_vsi_details}, SdLIP improves the overall score from 54.9 for DINOv3~\cite{simeoni2025dinov3} to 61.1 and leads on all eight question types of VSI-Bench~\cite{yang2025thinking}. The gains are especially pronounced for relative direction (64.2 vs.\ 53.8) and relative distance (62.0 vs.\ 56.2), while numerical estimation also improves, as shown by absolute distance (47.7 vs.\ 42.0). On 3DSRBench~\cite{ma20253dsrbench} (Table~\ref{tab:supp_3dsr_details}), SdLIP achieves 52.4 overall accuracy, compared with 49.0 for DINOv3. On EmbSpatial~\cite{du2024embspatial}
(Table~\ref{tab:supp_embspatial_details}), SdLIP outperforms the strongest baseline by 6.2 points overall (73.6 vs.\ 67.4) and achieves consistent gains across all three scene sources.

\noindent\textbf{Multi-image and viewpoint reasoning.} On MMSI-Bench~\cite{yang2026mmsi} (Table~\ref{tab:supp_mmsi_details}), SdLIP improves the average accuracy to 38.6, compared with 35.7 for WebSSL~\cite{fan2025scaling}. On MindCube~\cite{yin2025spatial} (Table~\ref{tab:supp_mindcube_details}), SdLIP improves the overall score from 65.4 to 67.3 over DINOv3~\cite{simeoni2025dinov3}, driven mainly by a substantial gain on rotation questions (62.5 vs.\ 51.0). On ViewSpatial~\cite{li2026viewspatial} (Table~\ref{tab:supp_viewspatial_details}), SdLIP achieves the best overall score (54.0 vs.\ 52.5), with clear improvements on person-based relative direction (45.1 vs.\ 37.2) and scene simulation (64.9 vs.\ 55.5).

\noindent\textbf{BLINK and SITE.} BLINK As shown in Table~\ref{tab:supp_blink_details}, SdLIP achieves 53.0, surpassing DINOv3 by 8.8 points. The most pronounced gain is on multi-view reasoning, where SdLIP achieves 85.0 compared with 48.1 for the strongest baseline. It also improves visual correspondence (52.3 vs.\ 36.6), relative depth (81.5 vs.\ 75.8), and reflectance (40.3 vs.\ 31.3). On SITE (Table~\ref{tab:supp_site_details}), SdLIP improves the overall CAA from 24.7 to 28.9 and leads on five of the six categories.

\begin{figure*}[t]
\centering
\includegraphics[width=0.95\linewidth]{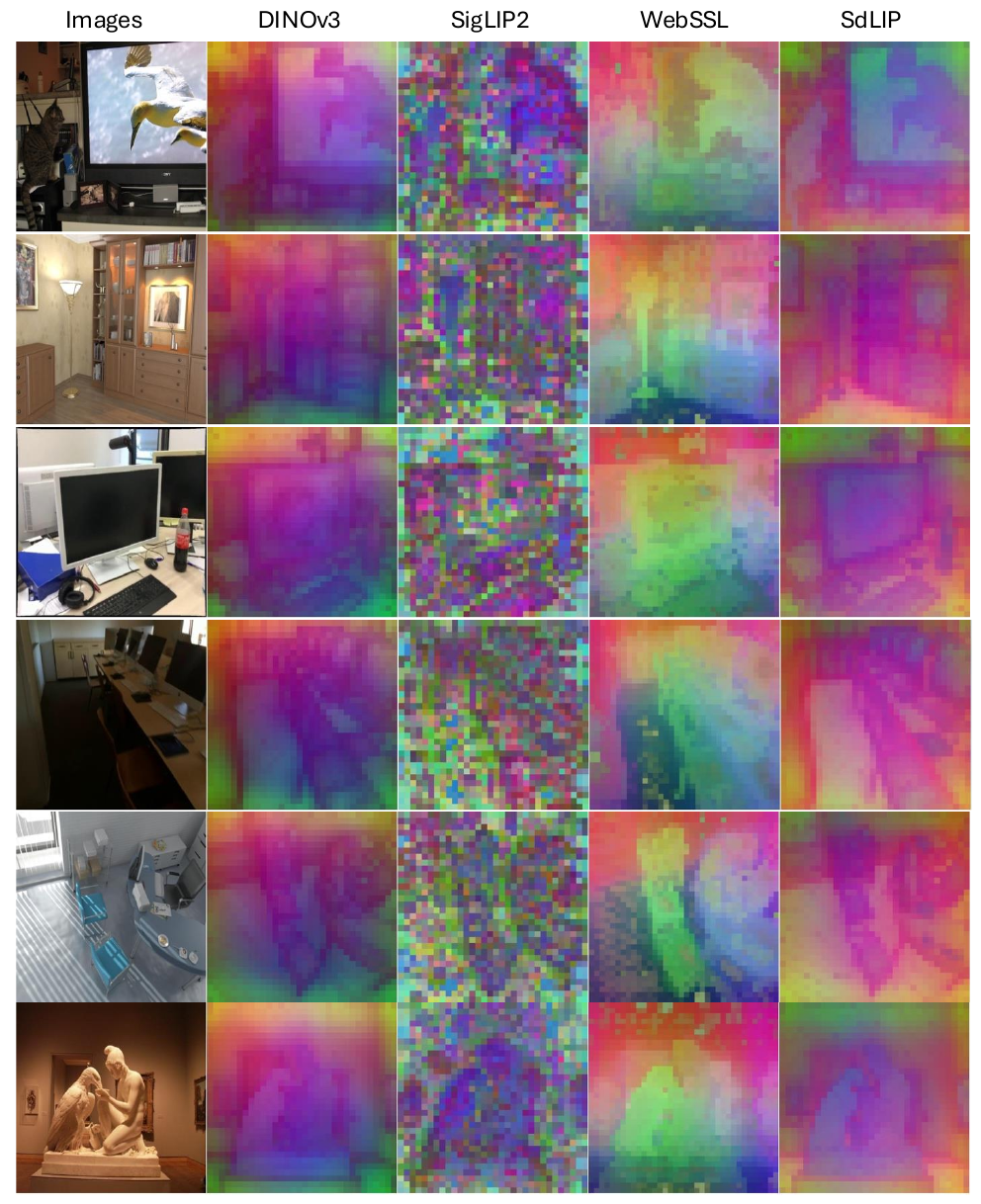}
\caption{
\textbf{PCA visualization of patch-level features on indoor scenes.} The first three principal components of the final patch features are used for color visualization. SdLIP produces coherent foreground regions while preserving the layout of screens in cluttered indoor environments.
}
\label{fig_pca3}
\end{figure*}

\begin{figure*}[t]
\centering
\includegraphics[width=0.95\linewidth]{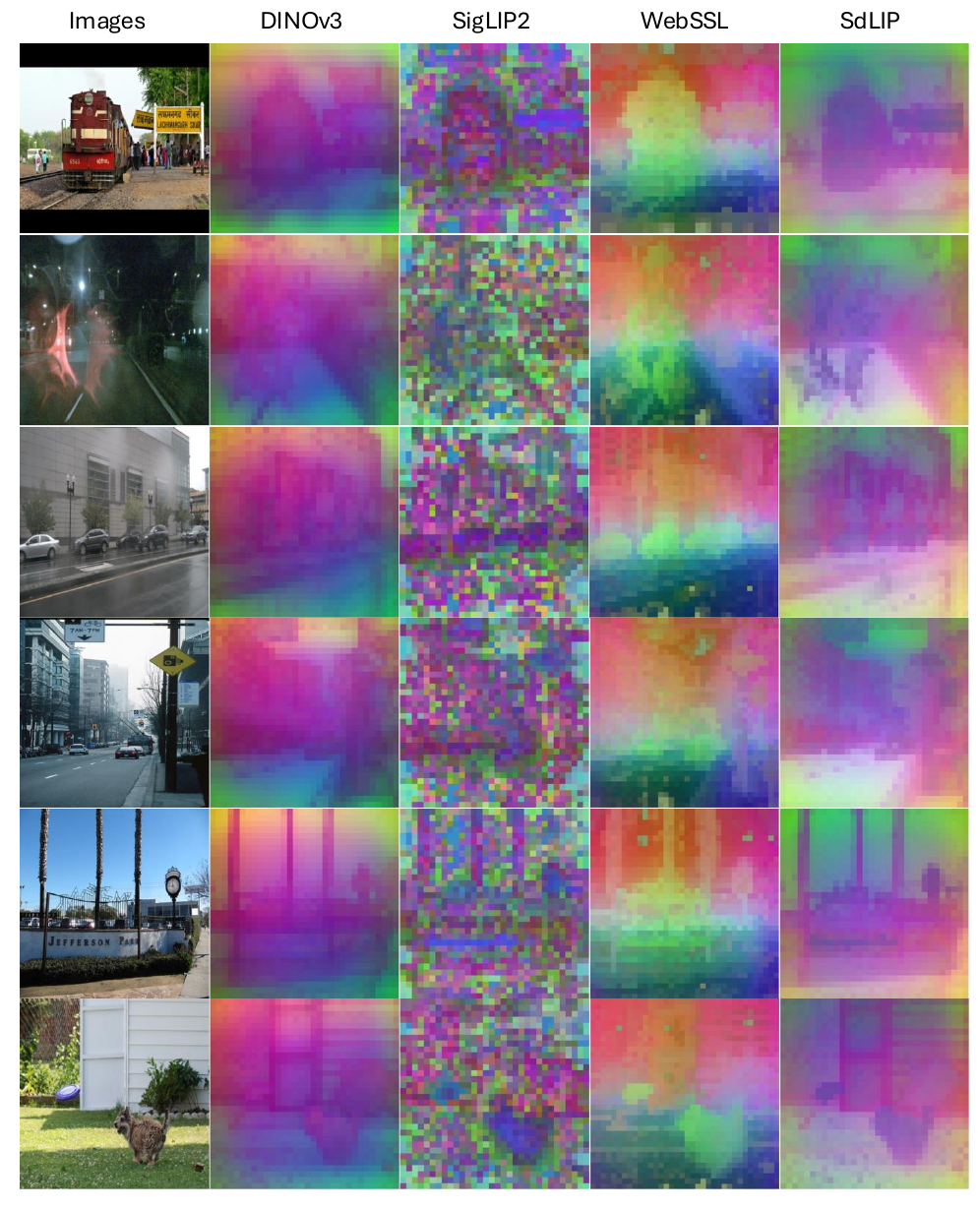}
\caption{
\textbf{PCA visualization of patch-level features on outdoor scenes.} The first three principal components of the final patch features are used for color visualization. SdLIP preserves coherent object regions and scene layouts under varying illumination and weather conditions.
}
\label{fig_pca4}
\end{figure*}

\begin{figure*}[t]
\centering
\includegraphics[width=0.95\linewidth]{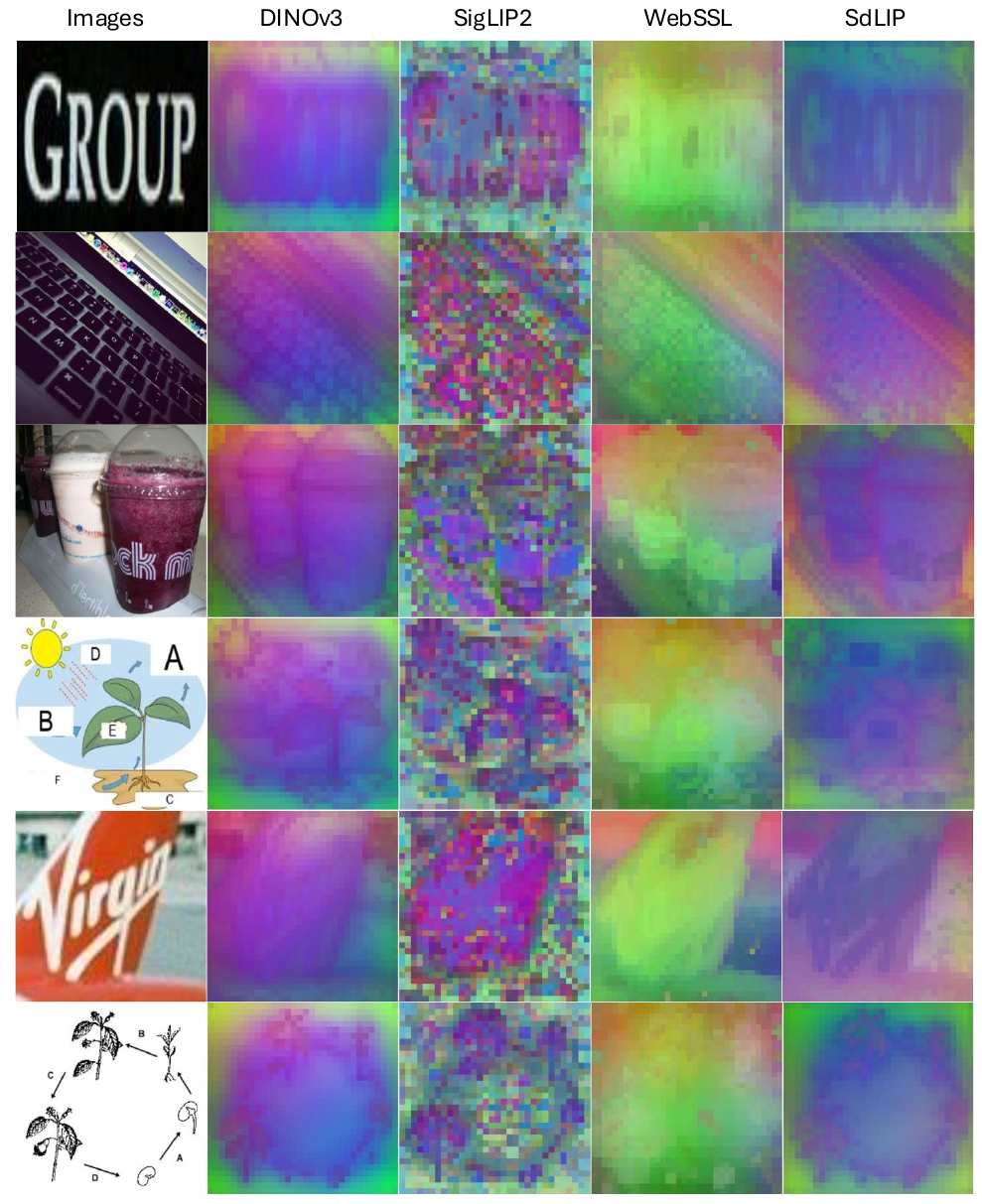}
\caption{
\textbf{PCA visualization of patch-level features on text scenes.} The first three principal components of the final patch features are used for color visualization. SdLIP better preserves the spatial organization of text signs, keyboards, and diagrams than the other vision encoders.
}
\label{fig_pca5}
\end{figure*}

\section{Visualization}
We provide additional PCA visualizations for indoor, outdoor, and text-centric scenes to further illustrate the stronger visual representations learned by SdLIP compared with other vision encoders, including DINOv3~\cite{simeoni2025dinov3}, SigLIP2~\cite{tschannen2025siglip}, and WebSSL~\cite{fan2025scaling}.

\subsection{Visualization on indoor scenes.}
Figure~\ref{fig_pca3} shows indoor scenes with cluttered backgrounds and diverse objects. DINOv3~\cite{simeoni2025dinov3} captures scene structure, but the transitions between adjacent regions tend to be less distinct than those produced by SdLIP. WebSSL~\cite{fan2025scaling} separates some large surfaces but is less consistent around object boundaries, while SigLIP2~\cite{tschannen2025siglip} produces highly fragmented maps. In comparison, SdLIP produces compact regions with clearer foreground--background separation compared to other vision encoders.

\subsection{Visualization on outdoor scenes.}
Figure~\ref{fig_pca4} covers traffic scenes, urban streets, and outdoor objects under daylight, nighttime, and adverse weather. SdLIP produces clearer and more coherent visual representations than DINOv3~\cite{simeoni2025dinov3}, even for narrow, elongated structures such as poles and signboards. WebSSL~\cite{fan2025scaling} more often emphasizes broad scene gradients, while SigLIP2~\cite{tschannen2025siglip} exhibits substantial patch-level fragmentation. The consistent organization across these examples suggests that SdLIP preserves better spatial structure under substantial appearance variation.

\subsection{Visualization on text scenes.}
Figure~\ref{fig_pca5} presents text-rich and structured images. SdLIP retains the layout of keyboards, diagrams, and logos, and produces visible character-shaped regions for text signs. In contrast, DINOv3~\cite{simeoni2025dinov3} and WebSSL~\cite{fan2025scaling} tend to produce coarser structures for text signs, while SigLIP2~\cite{tschannen2025siglip} shows strong high-frequency variation. These examples demonstrate that SdLIP preserves fine-grained spatial structure across both natural and text-centric inputs, further highlighting its effectiveness.

\stopcontents[supplementary]

%% file: main.bib
@String(IJCV = {Int. J. Comput. Vis.})

@String(CVPR= {IEEE Conf. Comput. Vis. Pattern Recog.})

@String(ICCV= {Int. Conf. Comput. Vis.})

@String(ECCV= {Eur. Conf. Comput. Vis.})

@String(ICLR = {Int. Conf. Learn. Represent.})

@String(IJCV  = {IJCV})

@String(CVPR  = {CVPR})

@String(ICCV  = {ICCV})

@String(ECCV  = {ECCV})

@String(NeurIPS  = {NeurIPS})

@String(ACL  = {ACL})

@String(ICLR  = {ICLR})

@inproceedings{liu2023visual,
  title={Visual instruction tuning},
  author={Liu, Haotian and Li, Chunyuan and Wu, Qingyang and Lee, Yong Jae},
  booktitle=NeurIPS,
  year={2023}
}

@inproceedings{xu2024demystifying,
  title={Demystifying clip data},
  author={Xu, Hu and Xie, Saining and Tan, Xiaoqing and Huang, Po-Yao and Howes, Russell and Sharma, Vasu and Li, Shang-Wen and Ghosh, Gargi and Zettlemoyer, Luke and Feichtenhofer, Christoph},
  booktitle=ICLR,
  year={2024}
}

@inproceedings{masry2022chartqa,
  title={Chartqa: A benchmark for question answering about charts with visual and logical reasoning},
  author={Masry, Ahmed and Tan, Jia Qing and Joty, Shafiq and Hoque, Enamul and others},
  booktitle=ACL,
  year={2022}
}

@inproceedings{mathew2021docvqa,
  title={Docvqa: A dataset for vqa on document images},
  author={Mathew, Minesh and Karatzas, Dimosthenis and Jawahar, CV},
  booktitle={WACV},
  year={2021}
}

@inproceedings{he2020momentum,
  title={Momentum contrast for unsupervised visual representation learning},
  author={He, Kaiming and Fan, Haoqi and Wu, Yuxin and Xie, Saining and Girshick, Ross},
  booktitle=CVPR,
  year={2020}
}

@inproceedings{hudson2019gqa,
  title={Gqa: A new dataset for real-world visual reasoning and compositional question answering},
  author={Hudson, Drew A and Manning, Christopher D},
  booktitle=CVPR,
  year={2019}
}

@inproceedings{zhai2023sigmoid,
  title={Sigmoid loss for language image pre-training},
  author={Zhai, Xiaohua and Mustafa, Basil and Kolesnikov, Alexander and Beyer, Lucas},
  booktitle=ICCV,
  year={2023}
}

@inproceedings{he2022masked,
  title={Masked autoencoders are scalable vision learners},
  author={He, Kaiming and Chen, Xinlei and Xie, Saining and Li, Yanghao and Doll{\'a}r, Piotr and Girshick, Ross},
  booktitle=CVPR,
  year={2022}
}

@article{oquab2023dinov2,
  title={Dinov2: Learning robust visual features without supervision},
  author={Oquab, Maxime and Darcet, Timoth{\'e}e and Moutakanni, Th{\'e}o and Vo, Huy and Szafraniec, Marc and Khalidov, Vasil and Fernandez, Pierre and Haziza, Daniel and Massa, Francisco and El-Nouby, Alaaeldin and others},
  journal={arXiv preprint arXiv:2304.07193},
  year={2023}
}

@article{dosovitskiy2020image,
  title={An image is worth 16x16 words: Transformers for image recognition at scale},
  author={Dosovitskiy, Alexey},
  journal={arXiv preprint arXiv:2010.11929},
  year={2020}
}

@article{bai2023qwenvl,
  title={Qwen-vl: A frontier large vision-language model with versatile abilities},
  author={Bai, Jinze and Bai, Shuai and Yang, Shusheng and Wang, Shijie and Tan, Sinan and Wang, Peng and Lin, Junyang and Zhou, Chang and Zhou, Jingren},
  journal={arXiv preprint arXiv:2308.12966},
  year={2023}
}

@inproceedings{lu2024mathvista,
  title={Mathvista: Evaluating mathematical reasoning of foundation models in visual contexts},
  author={Lu, Pan and Bansal, Hritik and Xia, Tony and Liu, Jiacheng and Li, Chunyuan and Hajishirzi, Hannaneh and Cheng, Hao and Chang, Kai-Wei and Galley, Michel and Gao, Jianfeng},
  booktitle=ICLR,
  year={2024}
}

@inproceedings{liu2024mmbench,
  title={Mmbench: Is your multi-modal model an all-around player?},
  author={Liu, Yuan and Duan, Haodong and Zhang, Yuanhan and Li, Bo and Zhang, Songyang and Zhao, Wangbo and Yuan, Yike and Wang, Jiaqi and He, Conghui and Liu, Ziwei and others},
  booktitle=ECCV,
  year={2024}
}

@inproceedings{gadre2023datacomp,
  title={Datacomp: In search of the next generation of multimodal datasets},
  author={Gadre, Samir Yitzhak and Ilharco, Gabriel and Fang, Alex and Hayase, Jonathan and Smyrnis, Georgios and Nguyen, Thao and Marten, Ryan and Wortsman, Mitchell and Ghosh, Dhruba and Zhang, Jieyu and others},
  booktitle=NeurIPS,
  year={2023}
}

@inproceedings{yue2024mmmu,
  title={Mmmu: A massive multi-discipline multimodal understanding and reasoning benchmark for expert agi},
  author={Yue, Xiang and Ni, Yuansheng and Zhang, Kai and Zheng, Tianyu and Liu, Ruoqi and Zhang, Ge and Stevens, Samuel and Jiang, Dongfu and Ren, Weiming and Sun, Yuxuan and others},
  booktitle=CVPR,
  year={2024}
}

@article{hiippala2021ai2d,
  title={AI2D-RST: a multimodal corpus of 1000 primary school science diagrams: T. Hiippala et al.},
  author={Hiippala, Tuomo and Alikhani, Malihe and Haverinen, Jonas and Kalliokoski, Timo and Logacheva, Evanfiya and Orekhova, Serafina and Tuomainen, Aino and Stone, Matthew and Bateman, John A},
  journal={Language Resources and Evaluation},
  year={2021}
}

@inproceedings{fu2024blink,
  title={Blink: Multimodal large language models can see but not perceive},
  author={Fu, Xingyu and Hu, Yushi and Li, Bangzheng and Feng, Yu and Wang, Haoyu and Lin, Xudong and Roth, Dan and Smith, Noah A and Ma, Wei-Chiu and Krishna, Ranjay},
  booktitle=ECCV,
  year={2024}
}

@inproceedings{geiger2012we,
  title={Are we ready for autonomous driving? the kitti vision benchmark suite},
  author={Geiger, Andreas and Lenz, Philip and Urtasun, Raquel},
  booktitle=CVPR,
  year={2012},
}

@inproceedings{tong2024cambrian,
  title={Cambrian-1: A fully open, vision-centric exploration of multimodal llms},
  author={Tong, Shengbang and Brown, Ellis and Wu, Penghao and Woo, Sanghyun and Middepogu, Manoj and Akula, Sai C and Yang, Jihan and Yang, Shusheng and Iyer, Adithya and Pan, Xichen and others},
  booktitle=NeurIPS,
  year={2024}
}

@inproceedings{fu2026mme,
  title={Mme: A comprehensive evaluation benchmark for multimodal large language models},
  author={Fu, Chaoyou and Chen, Peixian and Shen, Yunhang and Qin, Yulei and Zhang, Mengdan and Lin, Xu and Yang, Jinrui and Zheng, Xiawu and Li, Ke and Sun, Xing and others},
  booktitle=NeurIPS,
  year={2026}
}

@article{simeoni2025dinov3,
  title={Dinov3},
  author={Sim{\'e}oni, Oriane and Vo, Huy V and Seitzer, Maximilian and Baldassarre, Federico and Oquab, Maxime and Jose, Cijo and Khalidov, Vasil and Szafraniec, Marc and Yi, Seungeun and Ramamonjisoa, Micha{\"e}l and others},
  journal={arXiv preprint arXiv:2508.10104},
  year={2025}
}

@article{tschannen2025siglip,
  title={Siglip 2: Multilingual vision-language encoders with improved semantic understanding, localization, and dense features},
  author={Tschannen, Michael and Gritsenko, Alexey and Wang, Xiao and Naeem, Muhammad Ferjad and Alabdulmohsin, Ibrahim and Parthasarathy, Nikhil and Evans, Talfan and Beyer, Lucas and Xia, Ye and Mustafa, Basil and others},
  journal={arXiv preprint arXiv:2502.14786},
  year={2025}
}

@inproceedings{fan2025scaling,
  title={Scaling language-free visual representation learning},
  author={Fan, David and Tong, Shengbang and Zhu, Jiachen and Sinha, Koustuv and Liu, Zhuang and Chen, Xinlei and Rabbat, Michael and Ballas, Nicolas and LeCun, Yann and Bar, Amir and others},
  booktitle=CVPR,
  year={2025}
}

@inproceedings{bolya2026perception,
  title={Perception encoder: The best visual embeddings are not at the output of the network},
  author={Bolya, Daniel and Huang, Po-Yao and Sun, Peize and Cho, Jang Hyun and Madotto, Andrea and Wei, Chen and Ma, Tengyu and Zhi, Jiale and Rajasegaran, Jathushan and Bangalath, Hanoona and others},
  booktitle=NeurIPS,
  year={2026}
}

@inproceedings{mu2022slip,
  title={Slip: Self-supervision meets language-image pre-training},
  author={Mu, Norman and Kirillov, Alexander and Wagner, David and Xie, Saining},
  booktitle=ECCV,
  year={2022}
}

@article{li2024if,
  title={What if we recaption billions of web images with llama-3?},
  author={Li, Xianhang and Tu, Haoqin and Hui, Mude and Wang, Zeyu and Zhao, Bingchen and Xiao, Junfei and Ren, Sucheng and Mei, Jieru and Liu, Qing and Zheng, Huangjie and others},
  journal={arXiv preprint arXiv:2406.08478},
  year={2024}
}

@inproceedings{vaswani2017attention,
  title={Attention is all you need},
  author={Vaswani, Ashish and Shazeer, Noam and Parmar, Niki and Uszkoreit, Jakob and Jones, Llion and Gomez, Aidan N and Kaiser, {\L}ukasz and Polosukhin, Illia},
  booktitle=NeurIPS,
  year={2017}
}

@article{yang2025qwen3,
  title={Qwen3 technical report},
  author={Yang, An and Li, Anfeng and Yang, Baosong and Zhang, Beichen and Hui, Binyuan and Zheng, Bo and Yu, Bowen and Gao, Chang and Huang, Chengen and Lv, Chenxu and others},
  journal={arXiv preprint arXiv:2505.09388},
  year={2025}
}

@article{chen2025blip3,
  title={Blip3-o: A family of fully open unified multimodal models-architecture, training and dataset},
  author={Chen, Jiuhai and Xu, Zhiyang and Pan, Xichen and Hu, Yushi and Qin, Can and Goldstein, Tom and Huang, Lifu and Zhou, Tianyi and Xie, Saining and Savarese, Silvio and others},
  journal={arXiv preprint arXiv:2505.09568},
  year={2025}
}

@inproceedings{yang2025thinking,
  title={Thinking in space: How multimodal large language models see, remember, and recall spaces},
  author={Yang, Jihan and Yang, Shusheng and Gupta, Anjali W and Han, Rilyn and Fei-Fei, Li and Xie, Saining},
  booktitle=CVPR,
  year={2025}
}

@inproceedings{yang2026mmsi,
  title={Mmsi-bench: A benchmark for multi-image spatial intelligence},
  author={Yang, Sihan and Xu, Runsen and Xie, Yiman and Yang, Sizhe and Li, Mo and Lin, Jingli and Zhu, Chenming and Chen, Xiaochen and Duan, Haodong and Yue, Xiangyu and others},
  booktitle=ICLR,
  year={2026}
}

@inproceedings{yin2025spatial,
  title={Spatial mental modeling from limited views},
  author={Yin, Baiqiao and Wang, Qineng and Zhang, Pingyue and Zhang, Jianshu and Wang, Kangrui and Wang, Zihan and Zhang, Jieyu and Chandrasegaran, Keshigeyan and Liu, Han and Krishna, Ranjay and others},
  booktitle={ICCV Workshop},
  year={2025}
}

@inproceedings{ma20253dsrbench,
  title={3dsrbench: A comprehensive 3d spatial reasoning benchmark},
  author={Ma, Wufei and Chen, Haoyu and Zhang, Guofeng and Chou, Yu-Cheng and Chen, Jieneng and De Melo, Celso and Yuille, Alan},
  booktitle=ICCV,
  year={2025}
}

@inproceedings{du2024embspatial,
  title={Embspatial-bench: Benchmarking spatial understanding for embodied tasks with large vision-language models},
  author={Du, Mengfei and Wu, Binhao and Li, Zejun and Huang, Xuan-Jing and Wei, Zhongyu},
  booktitle={Annual Meeting of the Association for Computational Linguistics},
  year={2024}
}

@inproceedings{li2026viewspatial,
  title={Viewspatial-bench: Evaluating multi-perspective spatial localization in vision-language models},
  author={Li, Dingming and Li, Hongxing and Wang, Zixuan and Yan, Yuchen and Zhang, Hang and Chen, Siqi and Hou, Guiyang and Jiang, Shengpei and Zhang, Wenqi and Shen, Yongliang and others},
  booktitle=ECCV,
  year={2026}
}

@inproceedings{cai2026scaling,
  title={Scaling spatial intelligence with multimodal foundation models},
  author={Cai, Zhongang and Wang, Ruisi and Gu, Chenyang and Pu, Fanyi and Xu, Junxiang and Wang, Yubo and Yin, Wanqi and Yang, Zhitao and Wei, Chen and Zhou, Tongxi and others},
  booktitle=CVPR,
  year={2026}
}

@inproceedings{yang2026cambrian,
  title={Cambrian-s: Towards spatial supersensing in video},
  author={Yang, Shusheng and Yang, Jihan and Huang, Pinzhi and Brown, Ellis and Yang, Zihao and Yu, Yue and Tong, Shengbang and Zheng, Zihan and Xu, Yifan and Wang, Muhan and others},
  booktitle=ICLR,
  year={2026}
}

@article{guo2025seed1,
  title={Seed1. 5-vl technical report},
  author={Guo, Dong and Wu, Faming and Zhu, Feida and Leng, Fuxing and Shi, Guang and Chen, Haobin and Fan, Haoqi and Wang, Jian and Jiang, Jianyu and Wang, Jiawei and others},
  journal={arXiv preprint arXiv:2505.07062},
  year={2025}
}

@article{kim2024openvla,
  title={Openvla: An open-source vision-language-action model},
  author={Kim, Moo Jin and Pertsch, Karl and Karamcheti, Siddharth and Xiao, Ted and Balakrishna, Ashwin and Nair, Suraj and Rafailov, Rafael and Foster, Ethan and Lam, Grace and Sanketi, Pannag and others},
  journal={arXiv preprint arXiv:2406.09246},
  year={2024}
}

@article{black2024pi_0,
  title={pi0: A Vision-Language-Action Flow Model for General Robot Control},
  author={Black, Kevin and Brown, Noah and Driess, Danny and Esmail, Adnan and Equi, Michael and Finn, Chelsea and Fusai, Niccolo and Groom, Lachy and Hausman, Karol and Ichter, Brian and others},
  journal={arXiv preprint arXiv:2410.24164},
  year={2024}
}

@article{intelligence2025pi05,
  title={pi0.5: a Vision-Language-Action Model with Open-World Generalization},
  author={Intelligence, Physical and Black, Kevin and Brown, Noah and Darpinian, James and Dhabalia, Karan and Driess, Danny and Esmail, Adnan and Equi, Michael and Finn, Chelsea and Fusai, Niccolo and others},
  journal={arXiv preprint arXiv:2504.16054},
  year={2025}
}

@article{brohan2023rt,
  title={Rt-2: Vision-language-action models transfer web knowledge to robotic control},
  author={Brohan, Anthony and Brown, Noah and Carbajal, Justice and Chebotar, Yevgen and Chen, Xi and Choromanski, Krzysztof and Ding, Tianli and Driess, Danny and Dubey, Avinava and Finn, Chelsea and others},
  journal={arXiv preprint arXiv:2307.15818},
  year={2023}
}

@inproceedings{zheng2026x,
  title={X-vla: Soft-prompted transformer as scalable cross-embodiment vision-language-action model},
  author={Zheng, Jinliang and Li, Jianxiong and Wang, Zhihao and Liu, Dongxiu and Kang, Xirui and Feng, Yuchun and Zheng, Yinan and Zou, Jiayin and Chen, Yilun and Zeng, Jia and others},
  booktitle=ICLR,
  year={2026}
}

@inproceedings{liu2023libero,
  title={Libero: Benchmarking knowledge transfer for lifelong robot learning},
  author={Liu, Bo and Zhu, Yifeng and Gao, Chongkai and Feng, Yihao and Liu, Qiang and Zhu, Yuke and Stone, Peter},
  booktitle=NeurIPS,
  year={2023}
}

@article{mees2022calvin,
  title={Calvin: A benchmark for language-conditioned policy learning for long-horizon robot manipulation tasks},
  author={Mees, Oier and Hermann, Lukas and Rosete-Beas, Erick and Burgard, Wolfram},
  journal={IEEE Robotics and Automation Letters},
  year={2022}
}

@article{goodale1992separate,
  title={Separate visual pathways for perception and action},
  author={Goodale, Melvyn A and Milner, A David},
  journal={Trends in neurosciences},
  year={1992}
}

@inproceedings{wang2025site,
  title={Site: towards spatial intelligence thorough evaluation},
  author={Wang, Wenqi and Tan, Reuben and Zhu, Pengyue and Yang, Jianwei and Yang, Zhengyuan and Wang, Lijuan and Kolobov, Andrey and Gao, Jianfeng and Gong, Boqing},
  booktitle=ICCV,
  year={2025}
}

@article{bai2025qwen3vl,
  title={Qwen3-vl technical report},
  author={Bai, Shuai and Cai, Yuxuan and Chen, Ruizhe and Chen, Keqin and Chen, Xionghui and Cheng, Zesen and Deng, Lianghao and Ding, Wei and Gao, Chang and Ge, Chunjiang and others},
  journal={arXiv preprint arXiv:2511.21631},
  year={2025}
}

@article{zhu2025internvl3,
  title={Internvl3: Exploring advanced training and test-time recipes for open-source multimodal models},
  author={Zhu, Jinguo and Wang, Weiyun and Chen, Zhe and Liu, Zhaoyang and Ye, Shenglong and Gu, Lixin and Tian, Hao and Duan, Yuchen and Su, Weijie and Shao, Jie and others},
  journal={arXiv preprint arXiv:2504.10479},
  year={2025}
}

@inproceedings{yang2026visual,
  title={Visual spatial tuning},
  author={Yang, Rui and Zhu, Ziyu and Li, Yanwei and Huang, Jingjia and Yan, Shen and Zhou, Siyuan and Liu, Zhe and Li, Xiangtai and Li, Shuangye and Wang, Wenqian and others},
  booktitle=ECCV,
  year={2026}
}

@inproceedings{fan2026vlm,
  title={Vlm-3r: Vision-language models augmented with instruction-aligned 3d reconstruction},
  author={Fan, Zhiwen and Zhang, Jian and Li, Renjie and Zhang, Junge and Chen, Runjin and Hu, Hezhen and Wang, Kevin and Wang, Peihao and Qu, Huaizhi and Zhou, Shijie and others},
  booktitle=CVPR,
  year={2026}
}

@inproceedings{caron2021emerging,
  title={Emerging properties in self-supervised vision transformers},
  author={Caron, Mathilde and Touvron, Hugo and Misra, Ishan and J{\'e}gou, Herv{\'e} and Mairal, Julien and Bojanowski, Piotr and Joulin, Armand},
  booktitle=ICCV,
  year={2021}
}

@article{zhou2021ibot,
  title={ibot: Image bert pre-training with online tokenizer},
  author={Zhou, Jinghao and Wei, Chen and Wang, Huiyu and Shen, Wei and Xie, Cihang and Yuille, Alan and Kong, Tao},
  journal={arXiv preprint arXiv:2111.07832},
  year={2021}
}

@inproceedings{wan2024locca,
  title={Locca: Visual pretraining with location-aware captioners},
  author={Wan, Bo and Tschannen, Michael and Xian, Yongqin and Pavetic, Filip and Alabdulmohsin, Ibrahim and Wang, Xiao and Pinto, Andr{\'e} S and Steiner, Andreas and Beyer, Lucas and Zhai, Xiaohua},
  booktitle=NeurIPS,
  year={2024}
}

@inproceedings{tschannen2023image,
  title={Image captioners are scalable vision learners too},
  author={Tschannen, Michael and Kumar, Manoj and Steiner, Andreas and Zhai, Xiaohua and Houlsby, Neil and Beyer, Lucas},
  booktitle=NeurIPS,
  year={2023}
}

@article{bao2021beit,
  title={Beit: Bert pre-training of image transformers},
  author={Bao, Hangbo and Dong, Li and Piao, Songhao and Wei, Furu},
  journal={arXiv preprint arXiv:2106.08254},
  year={2021}
}

@article{qu2025spatialvla,
  title={Spatialvla: Exploring spatial representations for visual-language-action model},
  author={Qu, Delin and Song, Haoming and Chen, Qizhi and Yao, Yuanqi and Ye, Xinyi and Ding, Yan and Wang, Zhigang and Gu, JiaYuan and Zhao, Bin and Wang, Dong and others},
  journal={arXiv preprint arXiv:2501.15830},
  year={2025}
}

@article{bai2025qwen25vl,
  title={Qwen2.5-vl technical report},
  author={Bai, Shuai and Chen, Keqin and Liu, Xuejing and Wang, Jialin and Ge, Wenbin and Song, Sibo and Dang, Kai and Wang, Peng and Wang, Shijie and Tang, Jun and others},
  journal={arXiv preprint arXiv:2502.13923},
  year={2025}
}

@article{ouyang2025spacer,
  title={Spacer: Reinforcing mllms in video spatial reasoning},
  author={Ouyang, Kun and Liu, Yuanxin and Wu, Haoning and Liu, Yi and Zhou, Hao and Zhou, Jie and Meng, Fandong and Sun, Xu},
  journal={arXiv preprint arXiv:2504.01805},
  year={2025}
}

@inproceedings{wu2026reinforcing,
  title={Reinforcing spatial reasoning in vision-language models with interwoven thinking and visual drawing},
  author={Wu, Junfei and Guan, Jian and Feng, Kaituo and Liu, Qiang and Wu, Shu and Wang, Liang and Wu, Wei and Tan, Tieniu},
  booktitle=NeurIPS,
  year={2026}
}

@article{deng2025emerging,
  title={Emerging properties in unified multimodal pretraining},
  author={Deng, Chaorui and Zhu, Deyao and Li, Kunchang and Gou, Chenhui and Li, Feng and Wang, Zeyu and Zhong, Shu and Yu, Weihao and Nie, Xiaonan and Song, Ziang and others},
  journal={arXiv preprint arXiv:2505.14683},
  year={2025}
}

@article{loshchilov2017decoupled,
  title={Decoupled weight decay regularization},
  author={Loshchilov, Ilya and Hutter, Frank},
  journal={arXiv preprint arXiv:1711.05101},
  year={2017}
}

@article{zhou2019semantic,
  title={Semantic understanding of scenes through the ade20k dataset},
  author={Zhou, Bolei and Zhao, Hang and Puig, Xavier and Xiao, Tete and Fidler, Sanja and Barriuso, Adela and Torralba, Antonio},
  journal={IJCV},
  year={2019}
}

@article{everingham2010pascal,
  title={The pascal visual object classes (voc) challenge},
  author={Everingham, Mark and Van Gool, Luc and Williams, Christopher KI and Winn, John and Zisserman, Andrew},
  journal={IJCV},
  year={2010}
}

@inproceedings{silberman2012indoor,
  title={Indoor segmentation and support inference from rgbd images},
  author={Silberman, Nathan and Hoiem, Derek and Kohli, Pushmeet and Fergus, Rob},
  booktitle=ECCV,
  year={2012}
}

@article{hou2026dvd,
  title={DVD: Dynamic Vector Decoding for Efficient MLLM-based Perception},
  author={Hou, Jinghua and Liu, Zhe and Zhao, Hengshuang},
  journal={arXiv preprint arXiv:2610.12266},
  year={2026}
}

@inproceedings{liu2026streampi,
  title={StreamPI: Streaming multimodal temporal modeling for vision-language-action models},
  author={Liu, Zhe and Hou, Jinghua and Lu, Yuxiang and Yang, Zhenya and Fan, Xianzhe and Luo, Junwei and Li, Junyi and Han, Ruihua and Hou, Zhi and Zhao, Hengshuang},
  booktitle=NeurIPS,
  year={2026}
}

@article{chen2025blip3o,
  title={Blip3-o: A family of fully open unified multimodal models-architecture, training and dataset},
  author={Chen, Jiuhai and Xu, Zhiyang and Pan, Xichen and Hu, Yushi and Qin, Can and Goldstein, Tom and Huang, Lifu and Zhou, Tianyi and Xie, Saining and Savarese, Silvio and others},
  journal={arXiv preprint arXiv:2505.09568},
  year={2025}
}

@inproceedings{lu2026faster,
  title={Faster: Rethinking real-time flow vlas},
  author={Lu, Yuxiang and Liu, Zhe and Fan, Xianzhe and Yang, Zhenya and Hou, Jinghua and Li, Junyi and Ding, Kaixin and Zhao, Hengshuang},
  booktitle=NeurIPS,
  year={2026}
}

@inproceedings{liu2026drivepi,
  title={Drivepi: Spatial-aware 4d mllm for unified autonomous driving understanding, perception, prediction and planning},
  author={Liu, Zhe and Huang, Runhui and Yang, Rui and Yan, Siming and Wang, Zining and Hou, Lu and Lin, Di and Bai, Xiang and Zhao, Hengshuang},
  booktitle=CVPR,
  year={2026}
}

@article{chen2020improved,
  title={Improved baselines with momentum contrastive learning},
  author={Chen, Xinlei and Fan, Haoqi and Girshick, Ross and He, Kaiming},
  journal={arXiv preprint arXiv:2003.04297},
  year={2020}
}

@inproceedings{chen2021empirical,
  title={An empirical study of training self-supervised vision transformers},
  author={Chen, Xinlei and Xie, Saining and He, Kaiming},
  booktitle=CVPR,
  year={2021}
}

@article{sun2023eva,
  title={Eva-clip: Improved training techniques for clip at scale},
  author={Sun, Quan and Fang, Yuxin and Wu, Ledell and Wang, Xinlong and Cao, Yue},
  journal={arXiv preprint arXiv:2303.15389},
  year={2023}
}

@article{sun2024eva,
  title={Eva-clip-18b: Scaling clip to 18 billion parameters},
  author={Sun, Quan and Wang, Jinsheng and Yu, Qiying and Cui, Yufeng and Zhang, Fan and Zhang, Xiaosong and Wang, Xinlong},
  journal={arXiv preprint arXiv:2402.04252},
  year={2024}
}

@inproceedings{chuang2026meta,
  title={Meta clip 2: A worldwide scaling recipe},
  author={Chuang, Yung-Sung and Li, Yang and Wang, Dong and Yeh, Ching-Feng and Lyu, Kehan and Raghavendra, Ramya and Glass, Jim and Huang, Lifei and Weston, Jason and Zettlemoyer, Luke and others},
  booktitle=NeurIPS,
  year={2026}
}

@inproceedings{yang2026pursuit,
  title={In pursuit of pixel supervision for visual pre-training},
  author={Yang, Lihe and Li, Shang-Wen and Li, Yang and Lei, Xinjie and Wang, Dong and Mohamed, Abdelrahman and Xie, Saining and Zhao, Hengshuang and He, Kaiming and Xu, Hu},
  booktitle=CVPR,
  year={2026}
}

@inproceedings{chen2020simple,
  title={A simple framework for contrastive learning of visual representations},
  author={Chen, Ting and Kornblith, Simon and Norouzi, Mohammad and Hinton, Geoffrey},
  booktitle={ICML},
  year={2020}
}

@inproceedings{chen2020big,
  title={Big self-supervised models are strong semi-supervised learners},
  author={Chen, Ting and Kornblith, Simon and Swersky, Kevin and Norouzi, Mohammad and Hinton, Geoffrey E},
  booktitle=NeurIPS,
  year={2020}
}

@article{fu2026vision,
  title={Vision Pretraining for Dense Spatial Perception},
  author={Fu, Zelin and Tan, Bin and Sun, Changjiang and Liu, Shaohui and Zheng, Kecheng and Xu, Yinghao and Zhu, Xing and Shen, Yujun and Xue, Nan},
  journal={arXiv preprint arXiv:2607.05247},
  year={2026}
}

@article{li2026egothinker,
  title={Thinking with geometry: Active geometry integration for spatial reasoning},
  author={Li, Haoyuan and Cao, Qihang and Tang, Tao and Xiang, Kun and Guo, Zihan and Han, Jianhua and Bian, JiaWang and Xu, Hang and Liang, Xiaodan},
  journal={arXiv preprint arXiv:2602.06037},
  year={2026}
}

@article{li2026geothinkerF,
  title={GeoThinker-$ F $: Endogenous Predictive World Representations for Fast Spatial Intelligence},
  author={Li, Haoyuan and Cao, Qihang and Zhou, Huanyuan and Hu, Xin and Chen, Sijia and Guo, Zihan and Xiang, Kun and Nie, Yunshuang and Tang, Tao and Zheng, Xinlong and others},
  journal={arXiv preprint arXiv:2610.20592},
  year={2026}
}

@inproceedings{yang2026cambrianp,
  title={Cambrian-P: Pose-grounded video understanding},
  author={Yang, Jihan and Zhao, Zifan and Pan, Xichen and Yang, Shusheng and Zhang, Junyi and Xu, Hu and Li, Shang-Wen and Xie, Saining},
  booktitle=ECCV,
  year={2026}
}

@inproceedings{wang2025vggt,
  title={Vggt: Visual geometry grounded transformer},
  author={Wang, Jianyuan and Chen, Minghao and Karaev, Nikita and Vedaldi, Andrea and Rupprecht, Christian and Novotny, David},
  booktitle=CVPR,
  year={2025}
}

@inproceedings{wang2026vggt,
  title={VGGT-$\Omega$},
  author={Wang, Jianyuan and Chen, Minghao and Zhang, Shangzhan and Karaev, Nikita and Sch{\"o}nberger, Johannes and Labatut, Patrick and Bojanowski, Piotr and Novotny, David and Vedaldi, Andrea and Rupprecht, Christian},
  booktitle=CVPR,
  year={2026}
}

@article{ge2023planting,
  title={Planting a seed of vision in large language model, 2023},
  author={Ge, Yuying and Ge, Yixiao and Zeng, Ziyun and Wang, Xintao and Shan, Ying},
  journal={arXiv preprint arXiv:2307.08041},
  year={2023}
}

@inproceedings{li2023evaluating,
  title={Evaluating object hallucination in large vision-language models},
  author={Li, Yifan and Du, Yifan and Zhou, Kun and Wang, Jinpeng and Zhao, Xin and Wen, Ji-Rong},
  booktitle={EMNLP},
  year={2023}
}

@inproceedings{chen2024we,
  title={Are we on the right way for evaluating large vision-language models?},
  author={Chen, Lin and Li, Jinsong and Dong, Xiaoyi and Zhang, Pan and Zang, Yuhang and Chen, Zehui and Duan, Haodong and Wang, Jiaqi and Qiao, Yu and Lin, Dahua and others},
  booktitle=NeurIPS,
  year={2024}
}

@inproceedings{lu2022learn,
  title={Learn to explain: Multimodal reasoning via thought chains for science question answering},
  author={Lu, Pan and Mishra, Swaroop and Xia, Tanglin and Qiu, Liang and Chang, Kai-Wei and Zhu, Song-Chun and Tafjord, Oyvind and Clark, Peter and Kalyan, Ashwin},
  booktitle=NeurIPS,
  year={2022}
}

@inproceedings{singh2019towards,
  title={Towards vqa models that can read},
  author={Singh, Amanpreet and Natarajan, Vivek and Shah, Meet and Jiang, Yu and Chen, Xinlei and Batra, Dhruv and Parikh, Devi and Rohrbach, Marcus},
  booktitle=CVPR,
  year={2019}
}

@article{liu2024ocrbench,
  title={Ocrbench: on the hidden mystery of ocr in large multimodal models},
  author={Liu, Yuliang and Li, Zhang and Huang, Mingxin and Yang, Biao and Yu, Wenwen and Li, Chunyuan and Yin, Xu-Cheng and Liu, Cheng-Lin and Jin, Lianwen and Bai, Xiang},
  journal={Science China Information Sciences},
  year={2024}
}

@inproceedings{tong2024eyes,
  title={Eyes wide shut? exploring the visual shortcomings of multimodal llms},
  author={Tong, Shengbang and Liu, Zhuang and Zhai, Yuexiang and Ma, Yi and LeCun, Yann and Xie, Saining},
  booktitle=CVPR,
  year={2024}
}

@misc{realworldqa2024,
  title        = {RealWorldQA: A Benchmark for Real-World Spatial Understanding},
  author       = {{xAI}},
  year         = {2024},
}

@article{yuan2026qwen,
  title={Qwen-robotmanip technical report: Alignment unlocks scale for robotic manipulation foundation models},
  author={Yuan, Haoqi and Liang, Zhixuan and Chen, Anzhe and Wang, Ye and Li, Haoyang and Lin, Pei and Huang, Yiyang and Lei, Zixing and Zhang, Tong and Zhang, Jiazhao and others},
  journal={arXiv preprint arXiv:2606.17846},
  year={2026}
}

@article{wu2026pragmatic,
  title={A pragmatic vla foundation model},
  author={Wu, Wei and Lu, Fan and Wang, Yunnan and Yang, Shuai and Liu, Shi and Wang, Fangjing and Zhu, Qian and Sun, He and Wang, Yong and Ma, Shuailei and others},
  journal={arXiv preprint arXiv:2601.18692},
  year={2026}
}

@article{lipman2022flow,
  title={Flow matching for generative modeling},
  author={Lipman, Yaron and Chen, Ricky TQ and Ben-Hamu, Heli and Nickel, Maximilian and Le, Matt},
  journal={arXiv preprint arXiv:2210.02747},
  year={2022}
}

@inproceedings{roberts2021hypersim,
  title={Hypersim: A photorealistic synthetic dataset for holistic indoor scene understanding},
  author={Roberts, Mike and Ramapuram, Jason and Ranjan, Anurag and Kumar, Atulit and Bautista, Miguel Angel and Paczan, Nathan and Webb, Russ and Susskind, Joshua M},
  booktitle=ICCV,
  year={2021}
}

@article{cabon2020virtual,
  title={Virtual kitti 2},
  author={Cabon, Yohann and Murray, Naila and Humenberger, Martin},
  journal={arXiv preprint arXiv:2001.10773},
  year={2020}
}

@inproceedings{tosi2021smd,
  title={Smd-nets: Stereo mixture density networks},
  author={Tosi, Fabio and Liao, Yiyi and Schmitt, Carolin and Geiger, Andreas},
  booktitle=CVPR,
  year={2021}
}

@inproceedings{wang2020tartanair,
  title={Tartanair: A dataset to push the limits of visual slam},
  author={Wang, Wenshan and Zhu, Delong and Wang, Xiangwei and Hu, Yaoyu and Qiu, Yuheng and Wang, Chen and Hu, Yafei and Kapoor, Ashish and Scherer, Sebastian},
  booktitle={IROS},
  year={2020}
}

@inproceedings{yang2024depth,
  title={Depth anything: Unleashing the power of large-scale unlabeled data},
  author={Yang, Lihe and Kang, Bingyi and Huang, Zilong and Xu, Xiaogang and Feng, Jiashi and Zhao, Hengshuang},
  booktitle=CVPR,
  year={2024}
}

@article{yang2024depthv2,
  title={Depth anything v2},
  author={Yang, Lihe and Kang, Bingyi and Huang, Zilong and Zhao, Zhen and Xu, Xiaogang and Feng, Jiashi and Zhao, Hengshuang},
  journal=NeurIPS,
  year={2024}
}

@article{lu2026tilde,
  title={{TILDE}: {Teacher-in-the-Loop} Distillation from Embodied Foundation Models},
  author={Lu, Yuxiang and Liu, Yantong and Hou, Jinghua and Sun, Xueli and Han, Ruihua and Liu, Zhe and Zhao, Hengshuang},
  journal={arXiv preprint arXiv:2610.25376},
  year={2026}
}
